\documentclass[10pt]{article} % For LaTeX2e
\usepackage[preprint]{tmlr}
\usepackage{url,hyperref}

\usepackage{amsmath,amsfonts,bm}

\def\eqref#1{equation~\ref{#1}}
\def\1{\bm{1}}

\DeclareMathAlphabet{\mathsfit}{\encodingdefault}{\sfdefault}{m}{sl}
\SetMathAlphabet{\mathsfit}{bold}{\encodingdefault}{\sfdefault}{bx}{n}

\usepackage{xcolor}
\usepackage{amsmath}\allowdisplaybreaks
\usepackage{amsfonts,bm}
\usepackage{amssymb}
\usepackage{subcaption}
\usepackage{thmtools}
\usepackage{thm-restate}
\usepackage{etoc}

\def\eqref#1{equation~(\ref{#1})}
\def\1{\bf{1}}

\usepackage{amsthm}
\theoremstyle{plain}
\newtheorem{dfn}{Definition}

\newtheorem{lem}{Lemma}
\newtheorem{asm}{Assumption}

\newtheorem{prop}{Proposition}

\makeatletter
\def\Ddots{\mathinner{\mkern1mu\raise\p@
\vbox{\kern7\p@\hbox{.}}\mkern2mu
\raise4\p@\hbox{.}\mkern2mu\raise7\p@\hbox{.}\mkern1mu}}
\makeatother

\makeatletter
\newcommand*{\rom}[1]{\expandafter\@slowromancap\romannumeral #1@}
\makeatother

\usepackage{graphicx} % Required for inserting images
\usepackage{algpseudocode,algorithm}
\usepackage{enumitem}
\usepackage{booktabs}
\usepackage{threeparttable}
\usepackage{float}
\usepackage{tabularx}

\title{ClipVR-MGDA: Optimal Stochastic Algorithm for\\Generalized-Smooth Multi-Objective Optimization}

\author{\name Fangning Zhuo \email fzhuo@tamu.edu \\
      \addr Department of Computer Science and Engineering\\
      Texas A\&M University
      \AND
      \name Yufeng Yang \email yufeng.yang@tamu.edu \\
      \addr Department of Computer Science and Engineering\\
      Texas A\&M University
      \AND
      \name Yi Zhou \email yi.zhou@tamu.edu\\
      \addr Department of Computer Science and Engineering\\
      Texas A\&M University}

\def\month{MM}  % Insert correct month for camera-ready version
\def\year{YYYY} % Insert correct year for camera-ready version
\def\openreview{\url{https://openreview.net/forum?id=XXXX}} % Insert correct link to OpenReview for camera-ready version

\etocdepthtag.toc{main}
\begin{document}

\maketitle

\begin{abstract}
  Multi-objective optimization (MOO) has become increasingly important in modern machine learning applications. While many stochastic gradient-based methods have been developed for MOO, they typically suffer from suboptimal sample complexity for finding a Pareto stationary point. This has motivated MOCO+, a variance-reduced algorithm for MOO. However, its convergence guarantee relies on restrictive assumptions and applies only to smooth objective functions that are uncommon in applications with complex models. We develop \textit{ClipVR-MGDA}, an optimal stochastic algorithm for nonconvex MOO under a broad class of generalized-smooth objectives. \textit{ClipVR-MGDA} integrates a matrix-valued SPIDER estimator with updates based on the multiple-gradient descent algorithm (MGDA) to construct variance-reduced multi-gradient estimates across all objectives. To enable effective multi-gradient variance reduction under generalized-smooth objectives, we further introduce carefully designed gradient-clipping schemes for both the parameter update and the preference vector update. Under standard assumptions, we prove that \textit{ClipVR-MGDA} converges to an $\epsilon$-Pareto stationary point with the optimal $\mathcal{O}(\epsilon^{-3})$ sample complexity. Experiments on multi-task learning benchmarks demonstrate improved performance over existing baselines. 
\end{abstract}

\begingroup
\renewcommand{\thefootnote}{}
\footnotetext{We used ChatGPT to help prepare this manuscript.}
\endgroup

\section{Introduction}
Multi-objective optimization (MOO) provides a mathematical framework for learning problems in which multiple objectives need to be optimized simultaneously. It has been widely used in multi-task learning applications \citep{1stempiricalMGDAwork}, where different tasks or performance criteria may compete with each other. A standard formulation of MOO is written as
\begin{align*}
    \min_{x\in\mathcal X} F(x)
    :=
    \bigl(f^1(x),\ldots,f^K(x)\bigr),
    \label{eq:moo_problem}
\end{align*}
where $K$ is the total number of objectives, and each $f^k:\mathcal X\to\mathbb R$ denotes one objective. The minimum in this problem is understood with respect to the partial order induced by objective-wise comparison. In the stochastic setting, each objective is usually written as $f^k(x):=\mathbb{E}_{\xi}[f^k(x;\xi)]$ for a given variable $x$, where $\xi$ denotes a data sample.
Since different objectives may not admit a single common minimizer, MOO usually adopts \textit{Pareto optimality} and \textit{Pareto stationarity} as the solution concepts. Compared with the classical notion of stationarity for scalar optimization, these concepts better reflect the trade-offs among different objectives. 

A key challenge in MOO algorithm design is handling the conflicts among objective gradients, which may point in incompatible directions, so descending along one objective may improve one task while harming other tasks. This motivates constructing update directions that appropriately balance progress across objectives. The Multiple-Gradient Descent Algorithm (MGDA)~\citep{MGDA1stwork} addresses this issue by seeking a conflict-aware (CA) descent direction through solving a subproblem that maximizes the minimal improvement among objectives. Following this principle, several related methods, such as CAGrad \citep{CAGrad} and PCGrad \citep{PCGrad}, have been proposed to provide more systematic treatments of gradient conflict in MOO. This line of research has also been extended to the stochastic setting, yielding algorithms such as SMG \citep{SMG_arxiv}, MOCO \citep{MOCO} and MODO \citep{MODO}. 
%In particular, \citet{qimgda} further extended this principle to the design and analysis of stochastic MOO under generalized smooth objectives.

% Despite their simplicity, existing stochastic MOO algorithms are developed for smooth objective functions, which has been empirically shown to fail to hold for modern ML models such as deep networks and foundational models \citep{zhang2020why,li_gsmooth}. Moreover, they suffer from a suboptimal sample complexity caused by stochastic gradient variance of multiple objectives. This has motivated the development of variance-reduction technique for stochastic MOO, e.g., MOCO+ \citep{heshanSTORM}, which applies the STORM variance reduction scheme \citep{Cutkosky2019STORM} to MOO to reduce the stochastic gradient variance and achieved an improved complexity $\mathcal{O}(\epsilon^{-3})$. However, such a promising result is only established for smooth objectives and requires additional restrictive assumptions such as bounded gradients and Lipschitz continuous objectives, which also limit the practical performance of the algorithm in complex MOO problems. Therefore, This motivates us to develop a stochastic MOO algorithm under weaker assumptions.

Despite their simplicity, the existing stochastic MOO algorithms are designed for smooth objectives. This condition is often violated in modern ML models, including deep networks and foundation models \citep{zhang2020why,li_gsmooth}. In addition, these algorithms suffer from suboptimal sample complexity due to the variance of stochastic gradients across multiple objectives. These issues have recently motivated variance-reduced methods for stochastic MOO. For instance, the MOCO+ algorithm \citep{heshanSTORM} adapts the STORM variance-reduction scheme \citep{Cutkosky2019STORM} to reduce multi-objective gradient noise and achieves an improved sample complexity. However, its convergence guarantee is proved only under standard smooth objectives and relies on restrictive assumptions, such as uniformly bounded gradients and Lipschitz continuous objective functions, which further limit its practical performance in solving complex MOO problems. This motivates our goal in this work: 

\begin{list}{}{\leftmargin=2em \rightmargin=0pt}
\item \emph{Can we develop an efficient stochastic algorithm for nonconvex MOO beyond smooth objectives, avoiding restrictive assumptions, while achieving optimal sample complexity?}
\end{list}
    
%This constitutes this work, to develop an efficient stochastic algorithm for nonconvex MOO beyond smooth objectives without restrictive assumptions and achieves the optimal sample complexity.

\subsection{Our Contributions}
    We propose a new variance-reduction algorithm, named \textit{ClipVR-MGDA}, for nonconvex MOO under generalized-smooth objective functions. Our algorithm integrates a matrix-valued, variance-reduced multi-gradient estimator based on the SPIDER scheme \citep{Fang_SPIDER} with a double-clipping update rule, yielding the optimal sample complexity $\mathcal{O}(\epsilon^{-3})$ without requiring restrictive assumptions. Our main contributions are summarized as follows.

    \textbf{Mean-square generalized smoothness for MOO.} We introduce a mean-square generalized-smoothness condition (see Assumption \ref{asm:average_smooth}) to characterize objectives in stochastic nonconvex MOO. Under this condition, each objective admits a gradient-dependent mean-square smoothness parameter. This extends the classical mean-square smoothness condition commonly used in the analysis of variance reduction methods, and covers a broad class of modern machine learning models that exhibit generalized-smooth geometry.

    \textbf{Variance reduction for MOO without restrictive assumptions.} \textit{ClipVR-MGDA} provides the first variance reduction scheme for nonconvex MOO under generalized-smooth objectives. In particular, it leverages the SPIDER scheme to construct matrix-valued variance-reduced multi-gradient estimates across objectives. Compared with the existing variance-reduced MOO algorithm MOCO+ (which applies only to smooth objectives), our algorithm applies to the broader class of generalized-smooth MOO problems and avoids restrictive assumptions, including Lipschitz continuity of the objective functions and bounded gradients. Technically, we introduce a \textit{multi-objective tracking sequence} to track the evolution of variance-reduced multi-gradient across objectives along an arbitrary simplex direction. This tracking sequence is compatible with the conflict-aware structure of MGDA-type updates and enables a tight characterization of optimization progress in MOO. 
    %\brown{ Technically, our analysis framework of MOO needs various boundaries to get the optimal complexity, which can only be satisfied by estimates tracking gradient for all objectives simultaneously.}
    
\textbf{Double-clipping MGDA updates and optimal complexity.}
The variance-reduced multi-gradient estimator alone is insufficient to guarantee convergence. 
% This is because the standard clipping used in SPIDER fails to control the ???gradient/preference vector??? terms in the local descent lemma when dealing with generalized smooth objectives in MOO. 
{This is because the standard clipping used in SPIDER does not directly provide control of the estimator along arbitrary simplex directions, nor does it handle the additional preference-weight bias terms that arise when moving from single-objective optimization to generalized-smooth MOO.}
To address this issue, we propose a double-clipping scheme for the MGDA-type updates. For the  model parameter update, we apply a customized clipping rule 
to control the update increment, which is required both to stabilize variance reduction and to keep iterates within the local neighborhood where the generalized-smooth descent lemma remains valid. 
% For the preference vector update, we apply a separate clipping rule to control the update in the simplex and limit the accumulated bias in the variance-reduced multi-gradient estimate induced by changing weights across iterations. 
{For the preference vector update, we apply a separate clipping rule to control the update in the simplex and limit the accumulated bias induced by changing weights across iterations.} Together, these two clipping mechanisms, combined with the variance-reduced multi-gradient estimator, yield an optimal sample complexity for our algorithm.

%\brown{Moreover, there are other important technique details in the proof rely on the combination of the two clip step size.} Together, these two clipping steps provide a principled way to combine variance reduction, conflict-aware direction selection, and local generalized-smooth descent in a single algorithmic framework.

\section{Related Works}

\paragraph{Multi-objective optimization (MOO).} From the multi-objective optimization (MOO) viewpoint, multi-task learning can be treated as the simultaneous optimization of several task losses. In this formulation, the main challenge is to construct an update direction that balances potentially conflicting task gradients. Gradient-balancing methods address this issue by adjusting both the model update direction and the preference vector over objectives, so that different tasks can make balanced progress. A representative early work is \citet{1stempiricalMGDAwork}, which formulates multi-task learning (MTL) as a MOO problem and shows that MGDA \citep{MGDA1stwork} provides an effective framework for computing such common descent directions.

Existing gradient-balancing methods can be roughly organized into two lines. The first line focuses on practical conflict-mitigation rules. Methods such as CAGrad \citep{CAGrad}, IMTL-Grad \citep{IMTLGrad}, PCGrad \citep{PCGrad}, GradDrop \citep{GradDrop}, and RotoGrad \citep{Rotograd} modify, project, or rebalance task gradients to reduce conflicts during training. These methods are often effective in practice, but they generally do not provide strong convergence guarantees in stochastic nonconvex settings.

The second line studies MGDA-type algorithms with provable convergence guarantees. \citet{SMG_arxiv} establishes the first convergence result for stochastic MGDA, although the analysis requires growing batch sizes. Later works, including MoDo \citep{MODO} and SDMGrad \citep{SDMkaiyiJi}, remove this requirement by using double-sampling techniques to control the bias of gradient-related estimators while keeping the batch size fixed. MoCo \citep{MOCO} and its variance-reduced extension \citep{heshanSTORM} further improve estimation quality by introducing auxiliary tracking variables. However, many of these provable methods still rely on bounded-gradient assumptions. A notable exception is \citet{qimgda}, which proves convergence of double-sampling-based stochastic MGDA under generalized smoothness \citep{li_gsmooth}, thereby relaxing the bounded-gradient requirement. More recently, \citet{yang2026distributionallyrobustmultiobjectiveoptimization} further introduces a double-clipping technique to refine the convergence analysis.

\paragraph{Variance Reduction.} Variance reduction has played a central role in stochastic optimization by reducing the variance of gradient estimators while preserving relatively low per-iteration cost. Early methods such as SAGA \citep{Defazio2014SAGA} exploit stored gradient information in finite-sum problems, while recursive estimators such as SARAH \citep{Nguyen2017SARAH} further improve estimator efficiency through biased but tightly controlled updates. More recent methods, including SPIDER \citep{Fang_SPIDER} and STORM \citep{Cutkosky2019STORM}, show that recursive variance-reduction schemes can achieve near-optimal complexity guarantees for stochastic nonconvex optimization. These developments have made variance reduction a standard tool for designing theoretically grounded stochastic algorithms, and they also motivate its incorporation into gradient-balancing methods for multi-objective optimization.

\paragraph{Generalized Smoothness.} The standard $L$-smoothness has been shown to be restrictive for modern non-convex setting. In particular, \citet{zhang2020why} observed that the local smoothness level may vary significantly along the optimization trajectory and can grow with the gradient norm. It motivated the $(L_0,L_1)$-smoothness condition, under which the Hessian norm is controlled by a linear function of $\|\nabla f(x)\|$. Subsequent works further studied optimization under unbounded or relaxed smoothness conditions, including generalized SignSGD \citep{crawshaw2022robustness} and other adaptive methods \citep{crawshaw2022robustness,hubler2024parameter}. More general notions of generalized smoothness have also been proposed. \citet{chen2023generalized} introduced a broader generalized-smooth framework that covers functions beyond the classical $(L_0,L_1)$ setting, such as high-order polynomial and exponential-type objectives. \citet{li_gsmooth} studied both convex and nonconvex optimization under generalized smoothness and established the equivalence between Hessian-based $\ell$-smoothness and the local $(r,\ell)$-smoothness formulation. These results provide useful descent lemmas for algorithms whose updates are controlled by clipping or normalization.

% \red{
% 1. Preliminaries on Generalized Smoothness
% \\
% 2. MOO formulation, Pareto stationary. 
% \\
% 3. Discuss MGDA (smooth, Generalized-smooth), MOCO+ (vr for MOO), their limitations and challenges. add a table
% \\
% 4. Clipped VR for Generalized-Smooth MOO: Assumptions and propositions, algorithm design and motivation \& explanation, convergence analysis \& proof sketch and novelty.
% \\
% 5. Experiments
% }

\section{Preliminaries on Generalized-Smooth Functions}

%\blue{+Explain it. reason to def it. Motivation, connection see QiZhang's. Put def 3 to somewhere else}\\
\noindent The standard \(L\)-smoothness assumption has been widely adopted in the analysis of gradient-based optimization methods. It posits that a differentiable function \(f:\mathcal{X}\to\mathbb{R}\) has globally Lipschitz-continuous gradient, i.e., there exists \(L>0\) such that
\begin{align*}
    \|\nabla f(x)-\nabla f(y)\|\le L\|x-y\|,\quad\forall x,y\in\mathcal{X}.
\end{align*}
This condition provides a global control of gradient variation and underpins the classical descent lemma that is central to the convergence analysis of first-order methods. 
However, in many modern learning problems, particularly those involving deep neural networks and foundational models, their smoothness constants may fail to be globally bounded. Empirically, the smoothness parameter in such models often appears to scale with the gradient norm \citep{zhang2020why,li_gsmooth}. This observation motivates the following generalized smoothness condition \citep{li_gsmooth}.
\begin{dfn}[\emph{Generalized $\mathcal{L}$-smoothness, \citep{li_gsmooth}}]\label{def: gs}
A real-valued twice-differentiable function
$f : \mathcal{X} \to \mathbb{R}$
is called generalized $\mathcal{L}$-smooth if
    \begin{align*}
        \|\nabla^2 f(x)\| \leq \mathcal{L}(\|\nabla f(x)\|)
    \end{align*} almost everywhere in $\mathcal{X}$, where $\mathcal{L} : [0,+\infty) \to (0,+\infty)$ is a continuous non-decreasing function.
\end{dfn}

\noindent This definition recovers the standard $L$-smoothness when $\mathcal{L}$ is uniformly bounded. More generally, it allows the smoothness level to increase with the gradient norm $\|\nabla f(x)\|$, thereby capturing cases in which the Hessian spectrum cannot be controlled by a fixed global constant. A closely related definition is the following local generalized smoothness condition, which is often more convenient for establishing descent estimates along the iterates.
\begin{dfn}[\emph{$(r,\mathcal{L})$-smoothness, \citep{li_gsmooth}}] \label{def: rl_gs}
    Let $B(x,R)$ denote the Euclidean ball centered at $x$ with radius $R$. A real-valued differentiable function
    $f : \mathcal{X} \to \mathbb{R}$
    is called $(r,\mathcal{L})$-smooth if
    $
    B\bigl(x,\, r(\|\nabla f(x)\|)\bigr) \subseteq \mathcal{X}
    $
    for any $x \in \mathcal{X}$,
    and for any $x_1, x_2 \in B\bigl(x,\, r(\|\nabla f(x)\|)\bigr)$,
    \[
    \|\nabla f(x_1)-\nabla f(x_2)\|
    \le
    \mathcal{L}(\|\nabla f(x)\|)\,\|x_1-x_2\|,
    \]
    where $r,\mathcal{L} : [0,+\infty)\to(0,+\infty)$ are continuous functions, $r$ is non-increasing, $\mathcal{L}$ is non-decreasing.
\end{dfn}
\noindent The above definition implies that, around each point $x$, the function behaves like a smooth function on a neighborhood whose radius depends on $\|\nabla f(x)\|$. Within this neighborhood, the effective smoothness constant is $\mathcal{L}(\|\nabla f(x)\|)$. The following proposition connects this local definition with the generalized $\mathcal{L}$-smoothness in Definition \ref{def: gs}.
\begin{prop}[Equivalence of generalized smoothness, Proposition 3.2 in \citet{li_gsmooth}]
    Any $(r,\mathcal{L})$-smooth function is $\mathcal{L}$-smooth.
    Moreover, if $f$ is $\mathcal{L}$-smooth and is differentiable and closed within its open domain $\mathcal{X}$, then $f$ is $(r,m)$-smooth with $m(u) = \mathcal{L}(u+a)$, and $r(u) = \frac{a}{m(u)}$
    for any $a>0$.
\end{prop}
\noindent This equivalence allows us to switch flexibly between the Hessian-based generalized smoothness condition and the local generalized smoothness condition. In particular, as later we show, the $(r,m)-$smoothness is useful for verifying that each algorithmic update stays within a neighborhood in which a descent lemma applies.

\section{Multi-Objective Optimization and Existing Algorithms}
%We next introduce the multi-objective optimization formulation and the stationarity notion used throughout the paper. 
\subsection{Problem Formulation}
In contrast to single-objective optimization, which aims to minimize a single scalar objective function, multi-objective optimization (MOO) seeks to optimize multiple objective functions simultaneously. Specifically, we consider the following MOO problem
\begin{align*}
\text{(MOO):}  \quad  \min_{x\in\mathcal{X}} F(x):=(f^1(x), f^2(x), ..., f^K(x)),
\end{align*} 
where each $f^k:\mathcal X\to\mathbb R$ denotes the $k$-th objective function. Since $F(x)$ is vector-valued, the minimization above is understood with respect to the partial order induced by componentwise comparison, rather than the usual scalar order. Specifically, for two objective vectors $u,v\in\mathbb R^K$, we say that $u$ \textit{dominates} $v$ if $u^k\le v^k$ for all $k\in[K]$, with strict inequality for at least one objective. A feasible solution is \textit{Pareto optimal} if no other feasible solution improves at least one objective without worsening another.
This partial-order structure is a key distinction between MOO and scalar optimization. Because objectives may conflict, there may not exist a direction that decreases all objectives simultaneously. Accordingly, instead of the single-objective first-order condition $\|\nabla f(x)\|=0$, MOO quantifies first-order stationarity via the following notion of Pareto stationary. 

\begin{dfn}
    A point $x \in \mathbb{R}^m$ is a Pareto stationary point if $\min_{w \in \Delta_K} \|\nabla F(x)w\| = 0$, where $\Delta_K$ is the probability simplex over $[K]$. Furthermore, a point $x$ is an $\epsilon$-accurate Pareto stationary point if
    \[
    \min_{w \in \Delta_K} \|\nabla F(x)w\| \le \epsilon.
    \]
\end{dfn}
\noindent This definition is the multi-objective analogue of first-order stationarity in single-objective optimization. When the minimum value equals zero, there exists a convex combination of objective gradients that vanishes, indicating that no common first-order descent direction exists under the Pareto stationary criterion.

\subsection{Existing Stochastic Algorithms for MOO}
%\blue{(pt 3)+formulation, pareto stationary, note: MOCO+ limitation! Less is More, table here (asm, complexity)}\\
The multiple-gradient descent algorithm (MGDA) is a classical gradient-based method for MOO \citep{MGDA1stwork}. It uses a gradient descent update of the form $x_{t+1}=x_t-\alpha_t d(x_t)$, where $d(x)=\nabla F(x) w^*(x)$ is the balanced gradient, and the preference vector $w^*$ is obtained by solving the following subproblem.
\begin{align*}
    w^*(x)\in\arg\min_w\|\nabla F(x)w\|^2,
    ~~\text{s.t.}~~ w\in\Delta_K:=\left\{ w\in \mathbb{R}^K\mid \mathbf{1}^\top w=1,w\geq0\right\}.
\end{align*} 
Such balanced gradient addresses the issue that gradients of different objectives may conflict with one another by seeking an update direction that yields the best worst-case improvement across objectives. Many advanced MGDA variants have been proposed in the literature, e.g., \citep{CAGrad,MOCO,MODO,SDMkaiyiJi,SMG_arxiv,qimgda,CAGrad}. 
{In particular, \citet{SMG_arxiv} establish the convergence guarantee for stochastic MGDA under smooth and strongly convex objectives using growing batch sizes. 
\citet{qimgda} further establish the convergence of (stochastic) MGDA for nonconvex objectives under generalized smoothness using independent 
stochastic gradient samples, and establish a sample complexity of $\mathcal{O}(\epsilon^{-4})$ to achieve an $\epsilon$-Pareto stationary point. Please refer to Table \ref{tab:related_methods} for a comprehensive comparison of the existing stochastic algorithms for nonconvex MOO.
}
% \brown{Yes, but plz notice \citet{SMG_arxiv} mention: \url{https://www.sciencedirect.com/science/article/pii/S0377221718304831} is the first one to introduce stochastic MGDA, named SMGDA, but failed to identify a critical property about the stochastic multi-gradient direction, and as a consequence analyzed the method under strong and unnatural assumptions.  }
\begin{table}[H]
\centering
\setlength{\tabcolsep}{4pt}
\renewcommand{\arraystretch}{0.92}
\begin{threeparttable}
\caption{Comparison of related stochastic algorithms for nonconvex MOO.}
\label{tab:related_methods}
\begin{tabular}{cccc}
\toprule
Method & Smoothness$^{1}$ & Additional Assumption(s)$^{2}$ & Complexity$^{3}$ \\
\midrule
SMG \citep{SMG_arxiv} & (LS) & (OD) &  N/A \\
CR-MOGM \citep{CR-MOGM} & (LS) & (BF) and (BG) & $\mathcal{O}(\epsilon^{-4})$ \\
MoCo \citep{MOCO} & (LS) & (BF) and (BG)  & $\mathcal{O}(\epsilon^{-4})$ \\
MoDo \citep{MODO} & (LS) & (BG)  & $\mathcal{O}(\epsilon^{-4})$ \\
SDMGrad \citep{SDMkaiyiJi} & (LS) & (BG)  & $\mathcal{O}(\epsilon^{-4})$ \\
MOCO+ \citep{heshanSTORM} & (LS) & (BG)  & $\mathcal{O}(\epsilon^{-3})$ \\
Stochastic MGDA \citep{qimgda} & (GS) & None  & $\mathcal{O}(\epsilon^{-4})$ \\
\textbf{ClipVR-MGDA(ours)} & \textbf{(msGS)} & \textbf{None} & $\mathcal{O}(\epsilon^{-3})$ \\
\bottomrule
\end{tabular}
\begin{tablenotes}[flushleft]
% \footnotesize
\item[1] LS : $L$-smoothness; GS : generalized $\ell$-smoothness; msGS : mean-square generalized smoothness
\item[2] OD : optimal-direction in each iteration; BF : bounded function values; BG : bounded gradient.
\item[3] Complexity refers to the sample complexity for finding an $\epsilon$-Pareto stationary point. 
\end{tablenotes}
\end{threeparttable}
\end{table}

While simple and effective, existing stochastic MGDA methods for nonconvex MOO have suboptimal sample complexity. This motivates developing  variance-reduced algorithms for MOO. Recently, \citet{heshanSTORM} applied the STORM variance reduction scheme \citep{Cutkosky2019STORM} to improve the sample complexity of MGDA in nonconvex MOO. Specifically, the proposed MOCO+ algorithm takes the following updates.
\begin{align*}
    x_{t+1} & = x_t - \alpha_t Y_t w_t\\
    w_{t+1} &= \Pi_{\Delta^M}\left(w_t - \gamma_t Y_t^\top Y_t w_t\right)\\
    y_{t+1}^k&=\Pi_L\left(\nabla f^k(x_{t+1}, \xi_{t+1})+(1-\beta_{t+1})\left(y_{t}^k-\nabla f^k(x_t, \xi_{t+1})\right)\right),\;\forall k\in[K],
\end{align*} 
where the multi-objective gradient estimates $\{y^k\}_{k=1}^K$ are constructed via the STORM scheme. Under smooth objectives, \citet{heshanSTORM} proved that MOCO+ 
achieves the optimal sample complexity $\mathcal{O}(\epsilon^{-3})$.
Nevertheless, their convergence analysis relies on additional restrictive assumptions, such as Lipschitz continuity of the objective functions and bounded gradients.

In this work, we further advance variance-reduced methods for nonconvex MOO under generalized-smooth objective functions, and obtain the optimal sample complexity without the aforementioned restrictive assumptions.

\section{MGDA with Clipped Multi-Gradient Variance Reduction}
In this section, we propose \textit{ClipVR-MGDA}, a new algorithm aiming to establish  convergence in terms of $\epsilon$-Pareto stationary points for nonconvex MOO under the generalized-smooth geometry condition defined as Assumption \ref{asm:average_smooth}. \textit{ClipVR-MGDA} can also be viewed as a variance-reduced extension of stochastic MGDA under generalized smoothness \citep{qimgda}.

\subsection{Algorithm Design}
\begin{algorithm}[htbp]
\caption{\textbf{ClipVR-MGDA}}
\label{alg:GS-STORM-MGDA}
\begin{algorithmic}[1]
\State \textbf{Initialize:} $S_1,S_2,q,T,K,\beta,\rho,x_0,w_0$.
\For{$t=0,...,T-1$}
    \If{$t$ mod $q=0$}
        \State Compute $v^k_t=\nabla f^k_{S_1}(x_t),\,\forall k\in[K]$
    \Else
        \State Compute $v^k_t=v^k_{t-1}+\nabla f^k_{S_2}(x_t)-\nabla f^k_{S_2}(x_{t-1}),\,\forall k\in[K] $ 
    \EndIf
    \State Assemble $V_t=(v^1_t,...,v^K_t)$
    \State $x_{t+1} = x_t - \alpha_t V_tw_t$
    \State $w_{t+1} = \Pi_{\Delta^K}\!\left(w_t - \beta(\gamma_t V_t^\top V_t + \rho I_K)w_t \right)$
\EndFor
\end{algorithmic}
\end{algorithm}

 We present \textit{ClipVR-MGDA} in Algorithm \ref{alg:GS-STORM-MGDA}. Our algorithm design exhibits the following key features.
\begin{itemize}[leftmargin = *, topsep = 0pt]
    \item \textbf{Variance-reduced multi-gradient estimate.} {\textit{ClipVR-MGDA} utilizes a matrix-valued SPIDER estimator $V_t$ to approximate the multi-gradient in MOO. For each objective $k$, the corresponding gradient estimate $v_t^k$ is updated via the SPIDER recursion \citet{Fang_SPIDER}. Every $q$ iterations, a refresh step  with a large batch size $|S_1|$ is performed to align $V_t$ with $\nabla F(x_t)$; in the intermediate iterations, a smaller batch size $|S_2|$ is used for incremental updates.} This matrix-valued variance-reduced estimator tracks all objectives simultaneously (and hence any simplex-weighted combination), yields bounds over the simplex and is therefore central to our convergence analysis.

    \item \textbf{Double gradient-clipping.} {In order to stabilize the variance reduction updates under generalized-smooth objectives, we introduce two gradient-clipping parameters, i.e., $\alpha_t=\min\left\{c_1/\|V_tw_t\|,c_2\right\}$ and $\gamma_t=\min\left\{c_3/\|V_tw_t\|,c_4\right\}$ for some constants $c_1,c_2,c_3,c_4>0$. For the model parameter update, $\alpha_t$ controls the update increment of $x_t$, which is required both to stabilize variance reduction and to keep iterates within the local neighborhood where the generalized-smooth descent lemma remains valid. 
    % This is needed because many variance-reduction techniques require the step size to be bounded by a constant in order to control the estimator error. Moreover, under generalized smoothness, the local smoothness constant may depend on the gradient magnitude. Hence, large gradients are not ruled out and can lead to large local gradient variation, making both the $x_t$ update and the variance-reduced estimator more sensitive. The clipping on $\alpha_t$ therefore stabilizes the variance-reduced estimator and keeps the iterates within the local neighborhood where the generalized-smooth descent lemma remains valid, where generalized-smooth descent analysis can be applied.\\
    % \\
    For the preference vector update, $\gamma_t$ stabilizes the update of $w_t$ in the simplex. 
    We note that the clipping on $\alpha_t$ alone is not sufficient to guarantee convergence, since the instability induced by the variance-reduced estimator and the potentially large local gradient variation can propagate to the preference vector update. 
    Therefore, $\gamma_t$ is introduced to mitigate this effect on the simplex-weight dynamics and to limit the accumulated MOO-specific bias induced by changing weights across iterations. Together, these two clipping mechanisms yield a more balanced and stable MOO algorithm.}

    % \item \textbf{SPIDER integration in Double Clipping MGDA.}

    % The SPIDER's usage of clip step-size makes it naturally suitable to variance reduction tasks for Double-Clip MGDA, which justifies our choice of SPIDER over other popular variance reduction techniques. On the other hand, the multi-objective SPIDER estimator is used for multiple purposes in analysis, which we will show at the next section.
    % %try to find more explanation else

\end{itemize}

% This reformulation further motivates us to propose Algorithm 2, which eliminates the need to304
% accurately track ηi,∗ and avoids double sampling through the use of gradient clipping. \\
% \\
% The vanilla GD-style stochastic MOO algorithms as shown on \citet{qimgda}, the update-in-theory $w_{t+1}=\Pi_{\Delta_K}\!\left(w_t-\beta \bigl(\nabla F(w_t;\xi_{t})^\top\nabla F(w_t;\xi_{t})+\rho I\bigr)w_t\right)$ is replaced by 
% \begin{align*}
%     w_{t+1}=\Pi_{\Delta_K}\!\left(w_t-\beta \bigl(\nabla F(w_t;\xi_{t,1})^\top\nabla F(w_t;\xi_{t,2})+\rho I\bigr)w_t\right),
% \end{align*} where the added double sampling strategy giving unbiased estimator guarantee the quality of gradient estimator for update $w_t$.
\subsection{Technical Assumptions}
To establish convergence, we impose the following assumptions:
\begin{asm} \label{asm:bounded_val} 
     Each objective function $f^k:\mathcal{X}\to\mathbb{R},\,\forall k\in[K]$ is twice differentiable. There exists a constant $F_{init}>0$, such that $f^k(x_0)-f^{k,*} \le F_{init}$, where $f^{k,*}:=\inf_{x\in\mathcal{X}}f^k(x)> -\infty$.
\end{asm}
\begin{asm}\label{asm:stochatic_standard} The following statements hold regarding the stochastic gradient $\nabla f^k(x;\xi)$.
\begin{enumerate}[leftmargin=*]
    \item Unbiased Estimator: $\mathbb{E}_\xi[\nabla f^k(x;\xi)]=\nabla f^k(x)$.
    \item Bounded Variance: There exists some $\sigma\geq0$ such that 
    \begin{align*}
        \mathbb{E}_\xi[\|\nabla f^k(x;\xi)-\nabla f^k(x)\|^2]\leq\sigma^2,\quad\forall x\in\mathcal{X},k\in[K].
    \end{align*}
\end{enumerate}
\end{asm}

\begin{asm}[Mean-square generalized smoothness]\label{asm:average_smooth}
There exists a positive non-decreasing function $g:[0,\infty)\to(0,\infty)$
such that for all \(k\in[K]\) and all \(x,y\in\mathcal X\),
\[
\mathbb E_\xi\bigl\|\nabla f^k(x;\xi)-\nabla f^k(y;\xi)\bigr\|^2\le g\bigl(\|\nabla f^k(x)\|\bigr)^2\,\|x-y\|^2.
\]
There exists a constant \(a>0\), and denote $\ell(u):=g(u+a),\, r(u):=\frac{a}{\ell(u)}$ for all $u\ge 0$, such that $\ell$ is continuous non-decreasing, $r$ is non-increasing. Moreover, $B\!\left(x,\;r\bigl(\|\nabla f^k(x)\|\bigr)\right)\subseteq \mathcal X$ for every \(k\in[K]\) and every \(x\in\mathcal X\). Finally, $\varphi(s):=s^2/(2\ell(2s))$ is non-decreasing and unbounded.
\end{asm}

% \brown{The above mean-square generalized smoothness strengthen the generalized smoothness definition \ref{def: rl_gs}, introduced by \citet{li_gsmooth}, which is designed specially for stochastic structure, and recovers many multiple real-world setting. Plus, it's also aligned with the standard mean-square smoothness assumption.}

{The above mean-square generalized smoothness condition extends the generalized smoothness condition in Definition~\ref{def: rl_gs} introduced by \citet{li_gsmooth}, which holds for many modern machine learning models. This mean-square version is specially designed for the stochastic setting and is aligned with the standard mean-square smoothness assumption.}

% \noindent \blue{[I'm not sure whether to keep it as a corollary, or just simply delete it.]} Specially, for any positive non-decreasing function $G:[0,\infty)\to(0,\infty)$, and mean square generalized smoothness condition
% \begin{align*}
%     \mathbb{E}_\xi\|\nabla f^k(x;\xi)-\nabla f^k(y;\xi)\|^2\leq\mathbb{E}_\xi \left[ G(\|\nabla f^k(x;\xi)\|)^2 \right]\|x-y\|^2,
% \end{align*} we can define  $g(u):=\sqrt{\mathbb{E}_\xi[G(u+\|\nabla f^k(x;\xi)-\nabla f^k(x)\|)^2]}$, and then 
% \begin{align*}
%     \mathbb{E}_\xi \left[ G(\|\nabla f^k(x;\xi)\|)^2 \right]\leq \mathbb{E}_\xi \left[ G(\|\nabla f^k(x)\|+\|\nabla f^k(x)-\nabla f^k(x;\xi)\|)^2 \right]= g(\|\nabla f^k(x)\|)^2,
% \end{align*} by triangle-inequality, which directly implies
% \[
% \mathbb E_\xi\bigl\|\nabla f^k(x;\xi)-\nabla f^k(y;\xi)\bigr\|^2\le g\bigl(\|\nabla f^k(x)\|\bigr)^2\,\|x-y\|^2.
% \]

\begin{prop}\label{prop:avg_gsmooth_fcn}
Under Assumptions~\ref{asm:stochatic_standard} and~ \ref{asm:average_smooth}, the following statements hold for all \(k\in[K]\).

\begin{enumerate}[leftmargin=*]
    \item For all \(x,y\in\mathcal X\), we have
    \begin{align*}
        \mathbb E_\xi\bigl\|\nabla f^k(x;\xi)-\nabla f^k(y;\xi)\bigr\|^2\le \ell\bigl(\|\nabla f^k(x)\|\bigr)^2\,\|x-y\|^2,
    \end{align*} and
    \[
        \|\nabla f^k(x)-\nabla f^k(y)\|\le g\bigl(\|\nabla f^k(x)\|\bigr)\,\|x-y\|\le \ell(\|\nabla f^k(x)\|)\|x-y\|.
    \]

    \item The function \(f^k\) is \((r,\ell)\)-smooth, and hence \(\ell\)-smooth.

\end{enumerate}
\end{prop}

\subsection{Convergence Analysis}
We obtain the following convergence guarantee for \textit{ClipVR-MGDA}, showing in particular that it attains the optimal sample complexity $\mathcal{O}(\epsilon^{-3})$. 
% \begin{thm}\label{thm:SPIDER-Double-Clip_MGDA}
%     Let Assumptions \ref{asm:bounded_val}, \ref{asm:stochatic_standard} and \ref{asm:average_smooth} hold. Given $0<\theta, \epsilon<1$, set hyperparameters $n_0=\mathcal{O}(1), \beta=\mathcal{O}(\epsilon^{-2}),\rho=\mathcal{O}(\epsilon^2),\delta=\mathcal{O}(1), \eta_1=\Theta(\epsilon)$, and choose batch  sizes $S_1=\mathcal{O}(\epsilon^{-2}),S_2=\mathcal{O}(\epsilon^{-1}),q=O(\epsilon^{-1})$, clipping learning rates $\alpha_t=\delta\gamma_t=\min\left\{\frac{\eta_1}{n_0\ell(M+1)\|V_tw_t\|},\frac{1}{2n_0\ell(M+1)}\right\}$, $\gamma_t=\min\left\{\frac{\eta_1}{\|V_tw_t\|},\frac{1}{2}\right\}$, and \brown{stochastic gradient complexity} $T=\mathcal{O}(\epsilon^{-3})$. Then with probability at least $1-\theta$, the iterates generated by Algorithm \ref{alg:GS-STORM-MGDA} satisfies 
%     \begin{align*}
%         \frac{1}{T}\sum_{t=0}^{T-1}\|\nabla F(x_t)w_t\|\leq \epsilon.
%     \end{align*}
% \end{thm}

\begin{restatable}{thm}{spiderdoubleclipmgda}\label{thm:SPIDER-Double-Clip_MGDA}
    Let Assumptions~\ref{asm:bounded_val}, \ref{asm:stochatic_standard}, and \ref{asm:average_smooth} hold. 
    Given $0<\theta,\epsilon<1$, set hyperparameters $n_0=\mathcal{O}(1)$, $\beta=\mathcal{O}(\epsilon^{-2})$, $\rho=\mathcal{O}(\epsilon^2)$, $\delta=\mathcal{O}(1)$, and $\eta_1=\Theta(\epsilon)$. The parameters are chosen explicitly as in Appendix~\ref{app:clipvr_mgda_technical_lemmas}; the asymptotic orders below hold with $K$, $\theta$, $\sigma$, $F_{init}$, and the smoothness data fixed. 
    Choose batch sizes and block size $S_1=\mathcal{O}(\epsilon^{-2})$, $S_2=\mathcal{O}(\epsilon^{-1})$, and $q=\mathcal{O}(\epsilon^{-1})$. 
    Set the clipping learning rates as $\gamma_t=\min\{\frac{\eta_1}{\|V_tw_t\|},\frac{1}{2}\}$ and $\alpha_t=\delta\gamma_t=\min\{\frac{\eta_1}{n_0\ell(M+1)\|V_tw_t\|},\frac{1}{2n_0\ell(M+1)}\}$. 
    Then, with stochastic gradient complexity $\mathcal{O}(\epsilon^{-3})$, the iterates generated by Algorithm~\ref{alg:GS-STORM-MGDA} satisfy, with probability at least $1-\theta$,
    \begin{align*}
        \frac{1}{T}\sum_{t=0}^{T-1}\|\nabla F(x_t)w_t\|\leq \epsilon.
    \end{align*}
\end{restatable}

% \begin{thm}\label{thm:SPIDER-Double-Clip_MGDA}
%     Let Assumptions~\ref{asm:bounded_val}, \ref{asm:stochatic_standard}, and \ref{asm:average_smooth} hold. 
%     Given $0<\theta,\epsilon<1$, set hyperparameters $n_0=\mathcal{O}(1)$, $\beta=\mathcal{O}(\epsilon^{-2})$, $\rho=\mathcal{O}(\epsilon^2)$, $\delta=\mathcal{O}(1)$, and $\eta_1=\Theta(\epsilon)$. 
%     Choose batch sizes and block size $S_1=\mathcal{O}(\epsilon^{-2})$, $S_2=\mathcal{O}(\epsilon^{-1})$, and $q=\mathcal{O}(\epsilon^{-1})$. 
%     Set the clipping learning rates as $\gamma_t=\min\{\frac{\eta_1}{\|V_tw_t\|},\frac{1}{2}\}$ and $\alpha_t=\delta\gamma_t=\min\{\frac{\eta_1}{n_0\ell(M+1)\|V_tw_t\|},\frac{1}{2n_0\ell(M+1)}\}$. 
%     Then, with stochastic gradient complexity $\mathcal{O}(\epsilon^{-3})$, the iterates generated by Algorithm~\ref{alg:GS-STORM-MGDA} satisfy, with probability at least $1-\theta$,
%     \begin{align*}
%         \frac{1}{T}\sum_{t=0}^{T-1}\|\nabla F(x_t)w_t\|\leq \epsilon.
%     \end{align*}
% \end{thm}
The proof of the theorem can be found in Appendix~\ref{app:proof_final_convergence}.
Our analysis is based on a stopping-time argument. We first restrict the convergence analysis to the interval before the stopping time $\tau$. With a suitable definition of $\tau$, all local conditions required by generalized smoothness and variance reduction remain valid on this interval. The stopping time is used to localize the trajectory to the event on which the objective values, gradient norms, and SPIDER tracking errors remain controlled. After proving the desired descent estimate on this localized event, we choose the parameters so that the stopping event fails with probability at most $\theta$. We then decompose the descent inequality into the following three key components.
    \begin{align*}
            (F(x_{t+1})-F(x_t))w&\le
            -\frac{\alpha_t}{2}\big(1-\alpha_t\ell(M+1)\big)\|V_tw_t\|^2\\
            &\quad+\frac{\alpha_t}{2}\|(V_t-\nabla F(x_t))w\|^2
            - \alpha_t\langle V_tw-V_tw_t,V_tw_t\rangle,
    \end{align*} 
    which includes a main descent term $\|V_t w_t\|$, an estimation error term $\|(V_t-\nabla F(x_t))w\|$, and a multi-objective preference bias term $\langle V_t w - V_t w_t, V_t w_t\rangle$. This decomposition mirrors the classical descent structure in \citep{Fang_SPIDER,qimgda} while isolating the additional bias term introduced by the multi-objective and variance-reduced setting. 
    
The main technical novelties in handling these terms are summarized as follows:
\begin{itemize}[leftmargin = *, topsep = 0pt] 
    \item \textbf{Multi-gradient variance reduction.}
    Leveraging the recursive structure of SPIDER, we show that for any deterministic simplex vector $w$, the localized variance-reduced multi-gradient estimation error satisfies $\mathbb{E}[\mathbf{1}_{\{t\leq\tau\}}\|(V_t-\nabla F(x_t))w\|^2] = \mathcal{O}(\epsilon^2)$, including the first threshold crossing. This bound not only controls the estimation error term in the descent decomposition, but also supports the analysis of the clipped preference vector update, where residual terms involving $\|V_t^\top V_t w_t\|^2$ must be controlled via the localized matrix second-moment bound $\mathbb{E}[\mathbf{1}_{\{t\leq\tau\}}\|V_t-\nabla F(x_t)\|_{\mathrm{op}}^2]\leq K\eta_1^2$.
    % Thus, $V_t$ is not merely an estimator of the current descent direction $V_tw_t$; it tracks the whole multi-gradient matrix and allows the analysis to test the estimator error along arbitrary simplex directions.
    %This makes the estimator useful for controlling both the SPIDER bias and the MOO-specific bias generated by the simplex-weight update. 
    Importantly, the matrix bound also controls the adaptive preference weight $w_t$ in the final Pareto-stationarity argument without assuming independence between $w_t$ and the estimator error.
    
    \item \textbf{Double gradient-clipping.} The clipping parameter $\alpha_t$ (for the parameter update) is used to establish the localized estimation error bound $\mathbb{E}[\mathbf{1}_{\{t\leq\tau\}}\|(V_t-\nabla F(x_t))w\|^2] = \mathcal{O}(\epsilon^2)$ for deterministic $w$ and to control the increment $\|x_{t+1}-x_t\|\le \mathcal{O}(\epsilon)$, which both stabilizes the variance reduction scheme and keeps the iterates within the local neighborhood where the generalized-smooth descent lemma applies.
    The other clipping parameter $\gamma_t$ stabilizes the simplex-weight update. In particular, the preference bias term $-\alpha_t\langle V_t w - V_t w_t, V_t w_t\rangle$ is linked to a telescoping term of the form $\frac{\alpha_t}{\gamma_t}\bigl(\|w_t-w\|^2-\|w_{t+1}-w\|^2\bigr)$. Accordingly, we set the ratio $\delta=\alpha_t/\gamma_t$ to be constant so that these terms telescope across iterations. Finally, enforcing the clipping condition $\gamma_t\|V_tw_t\|\le \eta_1$ controls the residual terms induced by the projected preference update, preventing the matrix estimator $V_t$ from inducing unstable changes in the simplex variable.
\end{itemize}

\section{Experiments}
\label{sec:experiment}
% In this section, we empirically evaluate the proposed \textit{ClipVR-MGDA} on both synthetic and multi-task learning benchmarks. Our experiments are designed to validate two main claims. First, the variance-reduced estimator improves the control of stochastic multi-gradient noise and leads to faster convergence toward Pareto stationarity. Second, the proposed double-clipping mechanism stabilizes the algorithm in practical MOO settings and maintains competitive task performance.

% We conduct two groups of experiments. The synthetic experiment is designed to directly examine the variance-reduction mechanism and its effect on the sample complexity of reaching an approximate Pareto stationary point. The Multi-MNIST experiment evaluates the practical performance of \textit{ClipVR-MGDA} on a standard multi-task learning benchmark, including convergence speed, final accuracy, and final loss. 

% In this section, we empirically evaluate \textit{ClipVR-MGDA} on synthetic and multi-task learning benchmarks. 
% The experiments are designed to examine whether the variance-reduced estimator improves convergence toward Pareto stationarity and whether the double-clipping mechanism stabilizes training in practical MOO settings. We use synthetic experiments to test variance reduction under controlled noise levels, and Multi-MNIST to evaluate convergence speed and final task performance. \blue{[Remember to modify it after finishing experiments.]}

In this section, we evaluate \textit{ClipVR-MGDA} from the perspectives of Pareto stationarity and training stability. 
We compare \textit{ClipVR-MGDA} with several representative MOO baselines, including double-sampling MGDA~\citep{qimgda}, MoDo~\citep{MODO}, SDMGrad~\citep{SDMkaiyiJi}, MoCo~\citep{MOCO}, and MOCO+~\citep{heshanSTORM}. Algorithm-specific hyperparameter selection and refinement protocols are described in Appendix~\ref{app:experiment}. Each experiment is run with multiple random seeds. To ensure a fair comparison across methods with different batch size and update rule, we plot all curves against the cumulative number of gradient queries, rather than the iteration number. We refer to Section \ref{app:experiment} in the appendix for the ablation study and full experimental and hyperparameter details.

% The experiments are organized into controlled synthetic studies and standard multi-task learning benchmarks. The synthetic experiments directly verify whether variance reduction improves stochastic multi-gradient estimation and accelerates convergence toward Pareto stationarity. The Multi-MNIST experiments then test whether the proposed double-clipping mechanism stabilizes stochastic MGDA in practical deep MTL settings and improves final task performance compared with existing stochastic MOO baselines. The detail of proof is given in Appendix~\ref{app:experiment}. \blue{[Remember to modify it after finishing experiments.]}

\begin{figure}[ht]
    \centering
    % \includegraphics[width=0.4\textwidth]{misc/clean_test_acc_vs_gradient_queries_shaded.png}
    % \hspace{10pt}
    % \includegraphics[width=0.4\textwidth]{misc/clean_test_loss_vs_gradient_queries_shaded.png}
    \includegraphics[trim=48bp 35bp 16bp 60bp,clip,width=.3\linewidth]{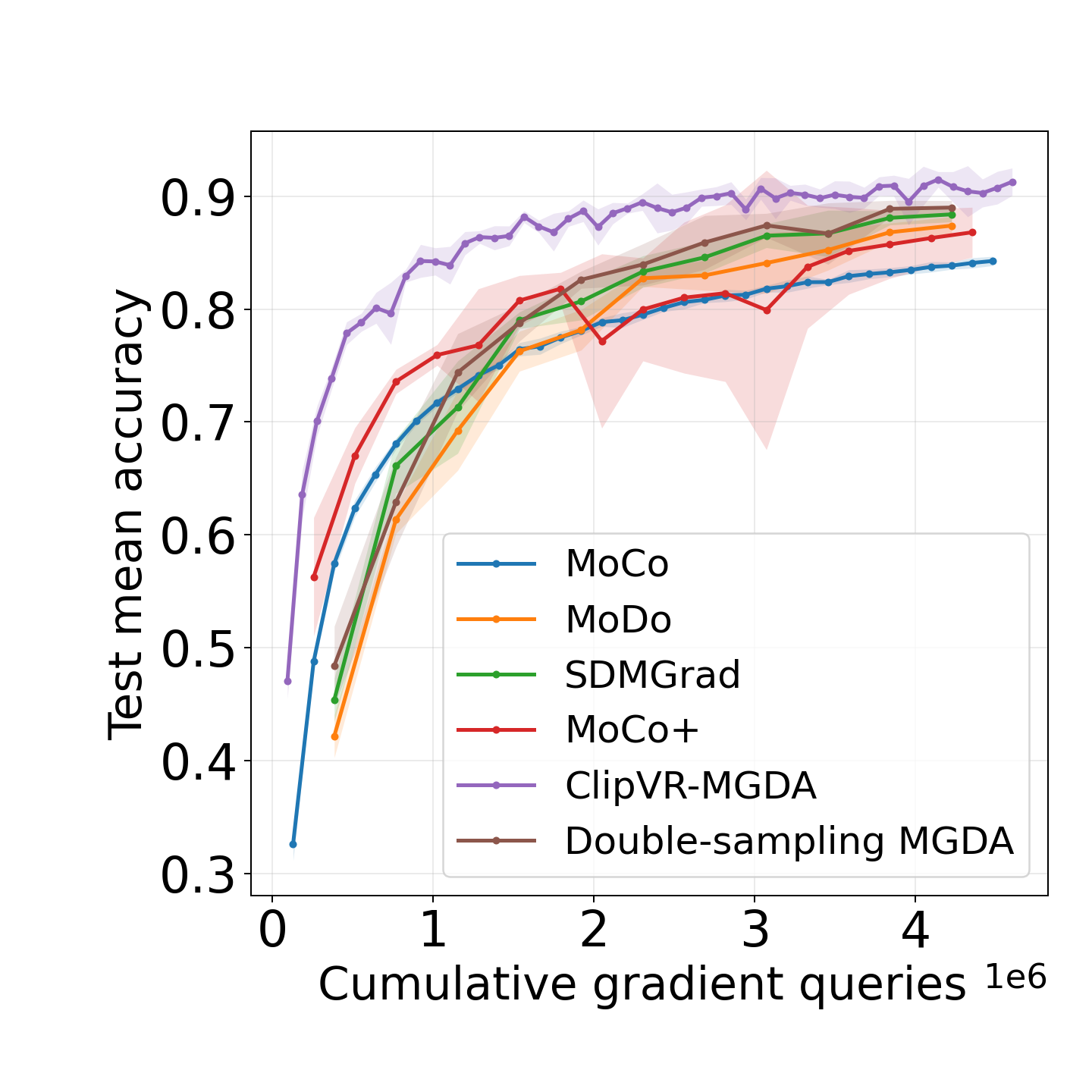}%
    \hspace{.02\linewidth}%
    \includegraphics[trim=48bp 35bp 16bp 60bp,clip,width=.3\linewidth]{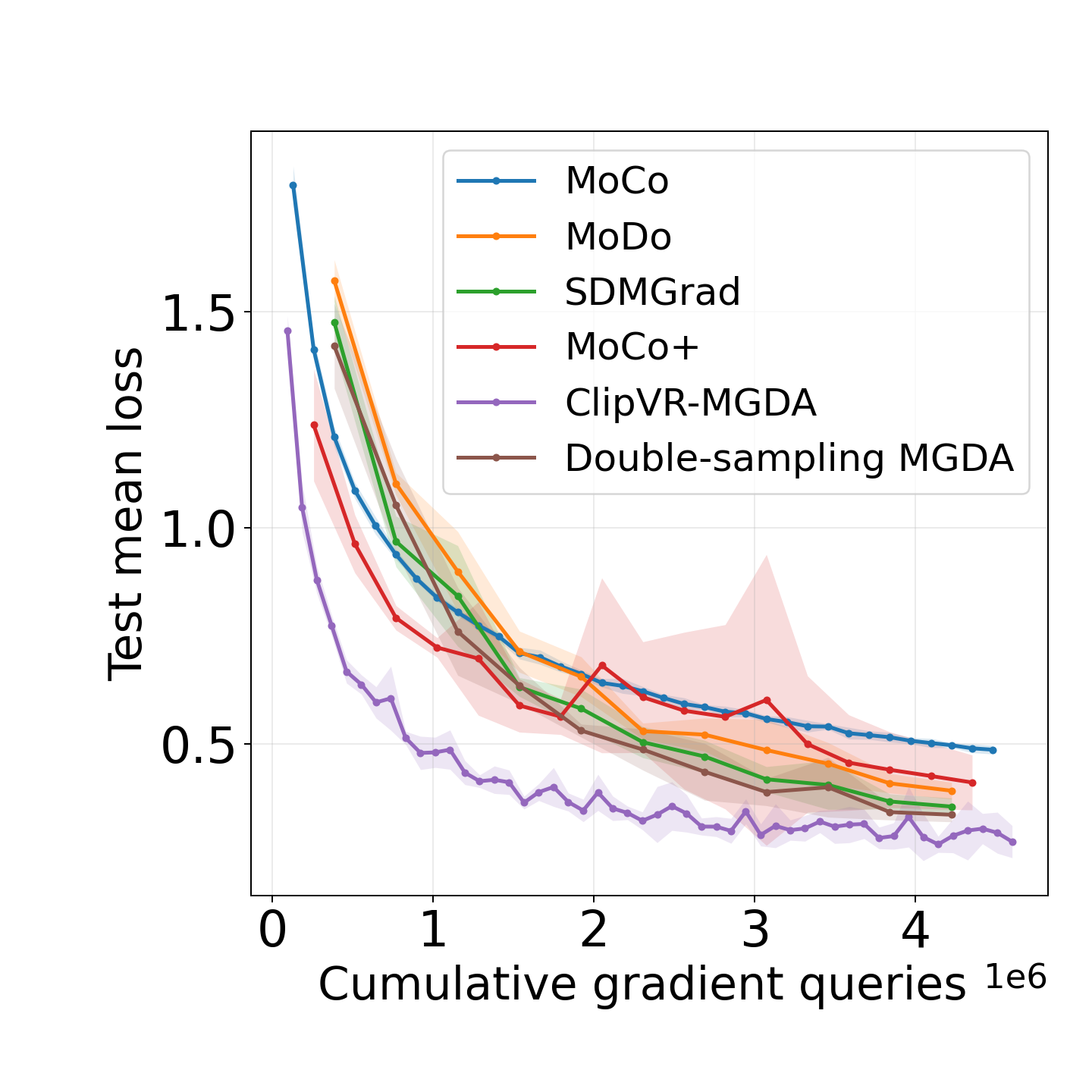}
    \caption{Test mean accuracy/loss vs. cumulative gradient queries on Multi-MNIST dataset}
    \label{fig:multi_mnist}
\end{figure}

\paragraph{Multi-MNIST.}
We conduct another experiment on the 2-digit Multi-MNIST benchmark \citep{mulitdigitmnist}, intending to compare \textit{ClipVR-MGDA} with baselines in real-world data. Most of the baseline implementations can be found on LibMTL \citep{lin2023libmtl}. We adopt the neural network architecture summarized in Table~\ref{tab:multimnist-network}, which consists of a shared encoder and two task-specific classification heads, for the left/right-digit classification task. Each task is trained with the cross-entropy loss using training batch size $128$ and test batch size $256$. We use method-specific step-size rules and hyperparameters, as reported in Table~\ref{tab:exp_multi-mnist_query-efficiency-hparams}. Performance is compared as a function of cumulative stochastic-gradient queries. The results in Figure~\ref{fig:multi_mnist} show that \textit{ClipVR-MGDA} is more query-efficient than the baselines, achieving the best test accuracy and test loss with the same cumulative gradient-query budget.

\paragraph{Synthetic Problems.}
We compare \textit{ClipVR-MGDA}, stochastic MGDA, and the baselines above
on two problems with three objectives in 20 dimensions: a quadratic
problem and a nonconvex problem without globally Lipschitz gradients.
We vary $\lambda$, the ratio of single-sample gradient-noise RMS to
initial objective-gradient RMS, across nine levels from $0$ to $512$.
All methods use the same five initialization seeds and a budget of
$768{,}000$ gradient queries per run. 

\begin{figure}[H]
    \centering
    \includegraphics[width=\textwidth]{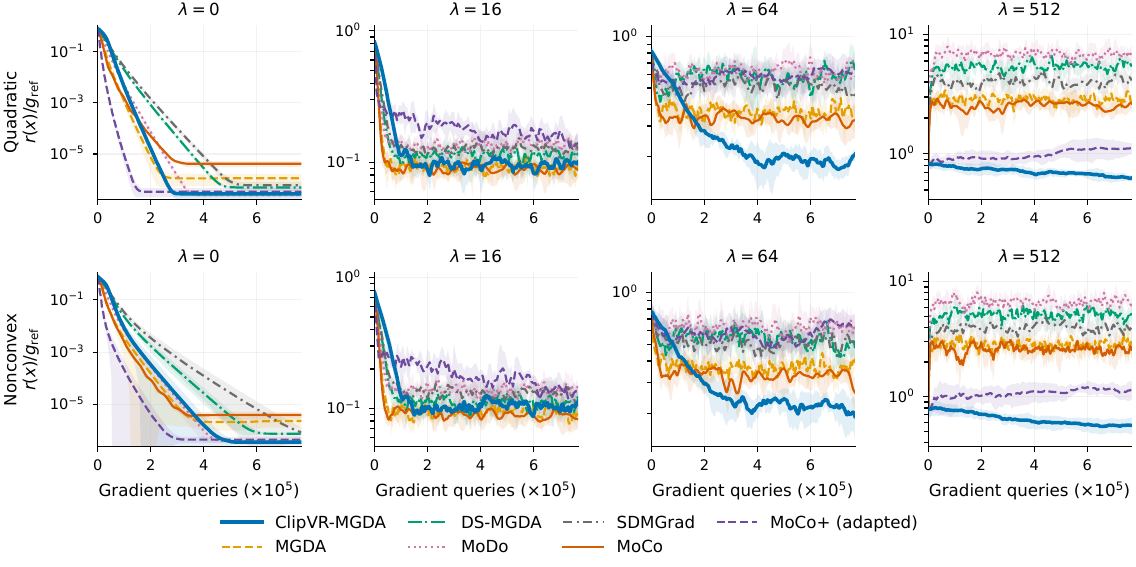}
    \caption{Normalized population Pareto residual versus cumulative stochastic-gradient queries on the quadratic (top) and nonconvex (bottom) problems. Noise levels are $\lambda=0,16,64,512$ from left to right. Curves show five-seed means with shading of $\pm1$ sample standard deviation. Lower is better.}
    \label{fig:synthetic}
\end{figure}

Figure~\ref{fig:synthetic} shows four representative noise levels. Some baselines perform better at low noise, but at $\lambda=64$ and $512$, ClipVR-MGDA achieves the lowest query-averaged normalized Pareto residual (query-AUC) on both problems when averaged over the five seeds (Table~\ref{tab:synthetic_auc_all}). At $\lambda=64$, its normalized Pareto residual is at or below $0.2$ at three consecutive checkpoints in all five quadratic runs and four of the five nonconvex runs. Appendix~\ref{app:synthetic_new} gives the full protocol and results.

\section{Conclusion}
In this work, we studied stochastic nonconvex MOO under generalized smoothness. We proposed ClipVR-MGDA, which combines matrix-valued SPIDER tracking with MGDA-style conflict-aware updates and a double-clipping mechanism for stabilizing both model and preference-vector updates. Under a mean-square generalized-smoothness condition, we established convergence to an $\epsilon$-Pareto stationary point with optimal $O(\epsilon^{-3})$ sample complexity, without requiring bounded gradients or Lipschitz continuity of the objective functions. Experiments on synthetic and multi-task learning benchmarks demonstrate improved query efficiency and training stability over existing stochastic MOO baselines.

\newpage
\nocite{*}
\bibliographystyle{tmlr}
\bibliography{reference}

\clearpage
\appendix
\onecolumn

\clearpage
\appendix
\onecolumn

\part*{Appendix}

\etocdepthtag.toc{appendix}

\etocsettagdepth{main}{none}
\etocsettagdepth{appendix}{subsection}

\etocsettocstyle
  {}
  {\vspace{1em}}

\tableofcontents
\clearpage
\allowdisplaybreaks

\section{Matrix-Valued Variance-Reduced Multi-Gradient Estimate Tracking} \label{app:matrix_vr_multigrad_tracking}
Following the principle of SPIDER \citep{Fang_SPIDER}, this section introduces the matrix-valued variance-reduced tracking framework used in our analysis. The goal is to track the multi-gradient matrix $\nabla F(x_t)$ and to control its estimation error along arbitrary simplex directions $w\in\Delta_K$.
\paragraph{Background.} For the multi-objective case, consider matrix-valued deterministic sequence 
\begin{align*}
    \{Q(x_t)\}_{t=0}^\infty:=\{(q^1(x_t),\ldots,q^K(x_t))\}_{t=0}^\infty,
\end{align*}
where \(q^k(x_t)\in\mathbb{R}^N\) for each \(k\in[K]\). Naturally, for any \(t\ge 1\), and any \(s\in\{1,\dots,t\}\), one can rewrite such sequence as 
\begin{align*}
  Q(x_t)
    &=Q(x_{t-s})+\sum_{\nu=t-s+1}^{t}\bigl(Q(x_\nu)-Q(x_{\nu-1})\bigr).
\end{align*}

% \begin{align*}
%     Q(x_t)=Q(x_0)+\sum_{\nu=1}^t\big(Q(x_\nu)-Q(x_{\nu-1})\big).
% \end{align*}
\noindent The SPIDER \citet{Fang_SPIDER} would like to construct a stochastic tracking sequence for \(Q(x_t)\) when only its unbiased stochastic estimator
\(\tilde Q(x_t;\xi_{t+1}):=\{(\tilde{q}^1(x_t;\xi_{t+1}),\ldots,\tilde q^K(x_t;\xi_{t+1}))\}_{t=0}^\infty\) is available instead of the exact quantity \(Q(x_t)\).\\
\\
To match our algorithmic timeline, let \(\mathcal F_t\) denote the information available \emph{before} drawing the fresh minibatch used to form \(V_t\). More precisely, \(\mathcal F_0\) contains the initialization, and \(\mathcal F_t=\sigma(\mathcal F_0,\xi_1,\ldots,\xi_t)\), where \(\xi_{t+1}\) denotes all fresh samples drawn at iteration \(t\). Thus \(x_t,w_t,V_{t-1}\) (where applicable) are \(\mathcal F_t\)-measurable, whereas \(V_t,x_{t+1},w_{t+1}\) are \(\mathcal F_{t+1}\)-measurable. Each minibatch is independent of the past and consists of independent samples; the two evaluations within a SPIDER difference use the same sample. For brevity, write \(\xi_{1:t+1}:=(\xi_1,\ldots,\xi_{t+1})\) and \(x_{0:t}:=(x_0,\ldots,x_t)\).\\
\\
Suppose that, for each \(\nu\ge 1\), we have access to an unbiased stochastic estimator $\tilde Q(x_\nu;\xi_{\nu+1})-\tilde Q(x_{\nu-1};\xi_{\nu+1})$ of the increment \(Q(x_\nu)-Q(x_{\nu-1})\), namely
\begin{align*}
    \mathbb{E}\Big[\tilde Q(x_\nu;\xi_{\nu+1})-\tilde Q(x_{\nu-1};\xi_{\nu+1})\mid \mathcal{F}_\nu\Big]=Q(x_\nu)-Q(x_{\nu-1}).
\end{align*}
Then we define the corresponding tracking estimator
\begin{align*}
    V_t
    &:=V_{t-s}+\sum_{\nu=t-s+1}^{t}
    \Bigl(\tilde Q(x_\nu;\xi_{\nu+1})-\tilde Q(x_{\nu-1};\xi_{\nu+1})\Bigr)
\end{align*}
% \begin{align*}
%     \hat Q(x_{0:t};\xi_{1:t+1})
%     :=\tilde 
%     Q(x_0)+\sum_{\nu=1}^t\Big(\tilde Q(x_\nu;\xi_{\nu+1})-\tilde Q(x_{\nu-1};\xi_{\nu+1})\Big),
% \end{align*}
where \(\tilde Q(x_0)\) is the initial estimator available at the beginning.\\
\\
\noindent For our task, taking \(Q(x_t)=\nabla F(x_t)\) and \(\tilde{Q}(x_t;\xi_{t+1})=\nabla F(x_t;\xi_{t+1}),\tilde{Q}(x_{t-1};\xi_{t+1})=\nabla F(x_{t-1};\xi_{t+1})\), its recursive update can be obtained by taking $s=1$, that is
\begin{align*}
    V_t=V_{t-1}+(\nabla F(x_t;\xi_{t+1})-\nabla F(x_{t-1};\xi_{t+1})).
\end{align*}
To further analyze the quality of this estimator, we typically consider two aspects: expectation and variance. The expectation characterizes its average accuracy and reveals whether the estimator exhibits systematic bias, namely, whether it deviates from the target quantity on average. The variance quantifies the magnitude of its stochastic fluctuations around the target quantity, and thus reflects the reliability of the estimator by describing how much random error is accumulated along the stochastic tracking process.\\
\\
Moreover, both of them should be conditional version, based on our goal to tracking a changing sequence, instead of  a fixed point.\\
\\
\underline{We first consider the expectation.} What is important here is the following propagation property:
\begin{align*}
    \mathbb E\!\left[V_t-Q(x_t)\mid \mathcal F_{t-s+1}\right]
    =
    \mathbb E\!\left[V_{t-s}-Q(x_{t-s})\mid \mathcal F_{t-s+1}\right]
    =
    V_{t-s}-Q(x_{t-s}),
\end{align*}
where we use the tower property together with the conditional unbiasedness of each stochastic increment. In other words, along the sub-path from \(t-s\) to \(t\), the SPIDER does not introduce any additional conditional bias to expectation: the conditional bias of \(V_t\) as an estimator of \(Q(x_t)\) is exactly the anchor error inherited from \(V_{t-s}\).\\
\\
Moreover, if \(V_{t-s}\) is an accurate estimator of \(Q(x_{t-s})\), then \(V_t\) remains accurate for \(Q(x_t)\) in expectation throughout the current block. In particular, if the restart estimator is exact, i.e., \(V_{t-s}=Q(x_{t-s})\), then
\begin{align*}
    \mathbb E\!\left[V_t-Q(x_t)\mid \mathcal F_{t-s+1}\right]=0,
\end{align*}
so \(V_t\) is conditionally unbiased for \(Q(x_t)\) within the block. More generally, even when \(V_{t-s}\) is only a stochastic but unbiased restart estimator, no further bias is accumulated inside the block; the estimation error of \(V_t\) is then governed by the variance accumulated from the local stochastic increment terms.
\\
\\
\underline{To analyze its variance}, it is enough to study its behavior on an arbitrary $w$, or at least fixed \(w\in\Delta_K\), which is all we care about. This is because \(V_t-Q(x_t)\) is a linear map, and a linear map is completely determined by its action on vectors. Hence, by characterizing \((V_t-Q(x_t))w\) for arbitrary \(w\in\Delta_K\), we obtain a precise description of the estimator error in all directions of interest. We formalize this below. Similar to the Prop. 1 in \citet{Fang_SPIDER}, we now give the bound as the second-moment for the bias caused by such estimation.

\section{Technical Lemmas for ClipVR-MGDA}\label{app:clipvr_mgda_technical_lemmas}
We first justify the self-bounding inequality used to localize the gradients.
Under Assumption~\ref{asm:average_smooth}, the domain is \(\mathcal X=\mathbb R^N\).
Indeed, fix \(z\in\mathcal X\). Proposition~\ref{prop:avg_gsmooth_fcn} bounds
\(\|\nabla f^k(y)\|\) uniformly for \(y\in\mathcal X\) in any bounded ball about \(z\).
The domain-ball condition therefore gives a uniform positive admissible radius
near any finite boundary point of \(\mathcal X\), ruling out such a boundary.
Since \(\mathcal X\) is nonempty (it contains \(x_0\)) and open, it must be all of \(\mathbb R^N\).
For \(s=\|\nabla f^k(x)\|\), integration of the deterministic two-point bound
along the segment to \(x-\nabla f^k(x)/g(s)\) gives
\begin{align*}
    f^k(x)-f^{k,*}\geq \frac{s^2}{2g(s)}
    \geq \frac{s^2}{2\ell(2s)}=\varphi(s).
\end{align*}
Let \(D:=F_{init}\), fix \(J_1:=31\), and choose the constants in the following order:
\begin{align*}
    F&:=\frac{320K(D+1)}{\theta},&
    M&:=\sup\{z\geq0\mid\varphi(z)\leq F\},&
    L&:=\ell(M+1),\\
    n_0&\geq\max\left\{1,\frac1a,\frac1L,\frac{K(M^2+1)}L\right\},&
    \delta&:=\frac1{n_0L},&
    \eta_1&:=\frac{\theta\epsilon}{4(J_1+\sqrt K)}.
\end{align*}
Here \(a\) is the constant in Assumption~\ref{asm:average_smooth};
\(F,M,L,n_0\) are chosen independently of \(\epsilon\).
For Theorem~\ref{thm:SPIDER-Double-Clip_MGDA}, set
\begin{align*}
    q&:=\left\lceil\max\left\{1,\frac{\sigma n_0}{\eta_1}\right\}\right\rceil,&
    S_1&:=\left\lceil\max\left\{1,\frac{2\sigma^2}{\eta_1^2}\right\}\right\rceil,&
    S_2&:=\left\lceil\max\left\{1,\frac{2q}{n_0^2}\right\}\right\rceil,\\
    \beta&:=\frac1{K(M^2+\eta_1^2)},&
    \rho&:=\min\left\{\sqrt{\frac{\eta_1^2}{\beta}},\eta_1^2\right\},&
    \gamma_t&:=\min\left\{\frac{\eta_1}{\|V_tw_t\|},\frac12\right\},\\
    \alpha_t&:=\delta\gamma_t
       =\min\left\{\frac{\eta_1}{n_0L\|V_tw_t\|},\frac1{2n_0L}\right\}.
\end{align*}
% while we instead take the parameters \textbf{exclusively for the case with lazy-update}:
% \begin{align*}
%    \eta_1=\eta_2:=\frac{\theta_2\epsilon}{4(J_2+\sqrt{K})}\in\Theta(\epsilon),\qquad \beta=\frac{1}{K(M^2+\eta_2^2)+\sqrt{K}(M+\eta_2)},\qquad \rho=\min\{\frac{\eta_2}{\rho},\sqrt{\eta_2^2/\beta},\eta_2^2\},
% \end{align*}

When \(V_tw_t=0\), the clipping rules are understood as
\(\gamma_t=1/2\) and \(\alpha_t=\delta/2\).
These integer batch and block sizes satisfy, with \(r_1:=\delta\eta_1\),
\begin{align*}
    \frac{\sigma^2}{S_1}\leq\frac{\eta_1^2}{2},\qquad
    \frac{qL^2r_1^2}{S_2}\leq\frac{\eta_1^2}{2},\qquad
    S_1\leq qS_2.
\end{align*}
They remain well defined when \(\sigma=0\).
Finally choose the deterministic horizon and error threshold as
\begin{align*}
    T&:=\left\lfloor\left(\frac{4D}{\delta}+\frac4\beta\right)\eta_1^{-2}\right\rfloor+1,
    & H_1^2&:=\frac{8KT\eta_1^2}{\theta}.
\end{align*}
We will use
\begin{align}
    \delta\leq1,\qquad \frac{\delta}{\beta}\leq1,\qquad
    C:=\delta T\eta_1^2\leq4D+5,\qquad \beta K\eta_1^2\leq1.
    \label{eq:stopping_constant_bounds}
\end{align}
Define the stopping times (with \(\inf\varnothing=+\infty\)) by
\begin{align*}
    \tau_1&:=\inf\{t\geq0\mid\exists k\in[K],\
                   f^k(x_{t+1})-f^{k,*}>F\}\wedge T,\\
    \tau_2&:=\inf\{t\geq0\mid\exists k\in[K],\
                   \|v_t^k-\nabla f^k(x_t)\|\geq H_1\}\wedge T,\\
    \tau&:=\min\{\tau_1,\tau_2\}.
\end{align*}
For \(0\leq t<T\), write
\begin{align*}
    E_t:=V_t-\nabla F(x_t),\qquad
    e_t^k:=v_t^k-\nabla f^k(x_t),\qquad
    I_t:=\mathbf1_{\{t\leq\tau\}}.
\end{align*}
The event \(\{t\leq\tau\}\) only checks violations at iterations \(s<t\);
hence \(I_t\) is \(\mathcal F_t\)-measurable. Equivalently, \(\tau\) is a
stopping time for the post-batch filtration \((\mathcal F_{t+1})_{t\geq0}\).
Since \(F\geq F_{init}\), the self-bounding inequality implies
\begin{align*}
    I_t=1\quad\Longrightarrow\quad
    f^k(x_t)-f^{k,*}\leq F,\qquad \|\nabla f^k(x_t)\|\leq M
    \quad\text{for all }k\in[K].
\end{align*}
In particular, these bounds hold at the first threshold crossing, before
the batch forming \(V_t\) is drawn.

\subsection{Decomposition of Multi-objective Descent Lemma}
Before proving the main theorem, we first present several lemmas needed for the proof, using the indexing of Algorithm~\ref{alg:GS-STORM-MGDA}.
\begin{lem} \label{lem:descent_decomposition}
    Under the assumptions and parameter choices of Theorem~\ref{thm:SPIDER-Double-Clip_MGDA}, fix $0\leq t<T$. On the event $\{t\leq\tau\}$, we have $\|\nabla f^k(x_t)\|\leq M$ for all $k\in[K]$. Then, for any $w\in\Delta_K$, we have
    \begin{align}
        F(x_{t+1})w-F(x_t)w
        &\leq -\frac{\eta_1\|V_tw_t\|-2\eta_1^2}{4n_0\ell(M+1)}
        + \underbrace{\frac{\alpha_t}{2}\|(V_t-\nabla F(x_t))w\|^2}_{B_1}
        - \underbrace{\alpha_t\langle V_tw-V_tw_t,V_tw_t\rangle}_{B_2}.
    \end{align}
    Here, $B_1$ denotes the variance-reduced estimate error, and $B_2$ denotes the MOO-specific bias from the mismatch between $w$ and $w_t$.
\end{lem}
\begin{proof}
    On \(\{t\leq\tau\}\), the preceding localization gives
    \(\|\nabla f^k(x_t)\|\leq M\) for all \(k\in[K]\).
    By the clipping rule and the choice \(n_0\geq1/a\),
\begin{align*}
    \|x_{t+1}-x_t\|
    =\|\alpha_tV_tw_t\|
    \leq\frac{\eta_1}{n_0\ell(M+1)}
    \leq\frac{a}{\ell(M+1)}
    \leq\frac{a}{\ell(M)}
    \leq r(\|\nabla f^k(x_t)\|).
\end{align*}
The segment from \(x_t\) to \(x_{t+1}\) therefore lies in \(\mathcal X\).
Integrating the deterministic two-point bound of
Proposition~\ref{prop:avg_gsmooth_fcn} gives the descent estimate with
coefficient \(\ell(\|\nabla f^k(x_t)\|)\leq\ell(M+1)\).
Thus, for each \(k\in[K]\),
\begin{align*}
    f^k(x_{t+1})
    &\le f^k(x_t)+\langle \nabla f^k(x_t),x_{t+1}-x_t\rangle
    +\frac{\ell(M+1)}{2}\|x_{t+1}-x_t\|^2 \\
    &\le f^k(x_t)-\alpha_t\langle \nabla f^k(x_t),V_tw_t\rangle
    +\frac{\alpha_t^2\ell(M+1)}{2}\|V_tw_t\|^2.
\end{align*}
Therefore, for any \(w\in\Delta_K\), where \(\Delta_K\) denotes the \(K\)-dimensional simplex,
\begin{align*}
    F(x_{t+1})w-F(x_t)w
    \le -\alpha_t\langle \nabla F(x_t)w,V_tw_t\rangle
    +\frac{\alpha_t^2\ell(M+1)}{2}\|V_tw_t\|^2.
\end{align*}

\noindent We next decompose the first term on the right-hand side into the main descent part and two bias/error terms. Specifically,
\begin{align*}
    -\alpha_t\langle\nabla F(x_t)w,V_tw_t\rangle
    &=-\alpha_t\langle \nabla F(x_t)w-V_tw_t,V_tw_t\rangle-\alpha_t\|V_tw_t\|^2 \\
    &=-\alpha_t\langle \nabla F(x_t)w-V_tw,V_tw_t\rangle
      -\alpha_t\langle V_tw-V_tw_t,V_tw_t\rangle
      -\alpha_t\|V_tw_t\|^2 \\
    &\le \frac{\alpha_t}{2}\|(V_t-\nabla F(x_t))w\|^2
      -\frac{\alpha_t}{2}\|V_tw_t\|^2
      -\alpha_t\langle V_tw-V_tw_t,V_tw_t\rangle,
\end{align*} where the last inequality is due to Young's inequality.\\
\\
Combining the above two inequalities, we obtain
\begin{align}
% \label{eq:Basic_Descent_Lemma}
\label{eq:Task_Specific_Descent_Lemma}
    F(x_{t+1})w-F(x_t)w
    &\le
    -\frac{\alpha_t}{2}\big(1-\alpha_t\ell(M+1)\big)\|V_tw_t\|^2
    + \frac{\alpha_t}{2}\|(V_t-\nabla F(x_t))w\|^2
    - \alpha_t\langle V_tw-V_tw_t,V_tw_t\rangle.
\end{align}
Next, using
\(\min\{|x|,x^2/2\}\ge |x|-2\) and \(
\alpha_t\le \frac{1}{2n_0\ell(M+1)}\le \frac{1}{2\ell(M+1)},
\)
we have
\begin{align*}
    \frac{\alpha_t}{2}\big(1-\ell(M+1)\alpha_t\big)\|V_tw_t\|^2
    &\ge \frac{\alpha_t}{4}\|V_tw_t\|^2 \\
    &= \frac{\eta_1^2}{4n_0\ell(M+1)}
    \min\left(
        \Big\|\frac{V_tw_t}{\eta_1}\Big\|,
        \frac{1}{2}\Big\|\frac{V_tw_t}{\eta_1}\Big\|^2
    \right) \\
    &\ge \frac{\eta_1\|V_tw_t\|-2\eta_1^2}{4n_0\ell(M+1)}.
\end{align*}
Therefore, following \eqref{eq:Task_Specific_Descent_Lemma}, we now have
\begin{align*}
    F(x_{t+1})w-F(x_t)w
    &\le -\frac{\eta_1\|V_tw_t\|-2\eta_1^2}{4n_0\ell(M+1)}
    + \frac{\alpha_t}{2}\|(V_t-\nabla F(x_t))w\|^2
    - \alpha_t\langle V_tw-V_tw_t,V_tw_t\rangle \notag\\
    &=
    -\frac{\eta_1\|V_tw_t\|}{4n_0\ell(M+1)}
    +\frac{\eta_1^2}{2n_0\ell(M+1)}
    + \frac{\alpha_t}{2}\|(V_t-\nabla F(x_t))w\|^2
    - \alpha_t\langle V_tw-V_tw_t,V_tw_t\rangle.
\end{align*}

\end{proof}

\subsection{A Unified Bound for the Steps with $w_t$ Update}
In this part, we derive a unified one-step estimate for the iterations where $w_t$ is updated. This bound will be used to derive the descent estimate lemma needed for the summation argument.
\begin{lem}\label{lem:Yang_Descent_Lemma}
    Under the assumptions of Theorem~\ref{thm:SPIDER-Double-Clip_MGDA}, suppose the conditions of Lemma~\ref{lem:descent_decomposition} hold. 
    Then, for any reference vector $w\in\Delta_K$ and $0\leq t<T$, the following bounds hold on $\{t\leq\tau\}$:
    \begin{align}
    \label{eq:Yang's_Descent_Lemma}
        F(x_{t+1})w-F(x_t)w
        &\leq-\frac{\eta_1\|V_t w_t\|}{4n_0\ell(M+1)}
        +\frac{\alpha_t}{2}\|(V_t-\nabla F(x_t))w\|^2
        +\frac{\delta}{2\beta}(\|w_t-w\|^2-\|w_{t+1}-w\|^2) \notag\\
        &\quad+\delta\rho+\delta\beta\rho^2
        +2\delta\beta\eta_1^2\|V_t-\nabla F(x_t)\|^2
        +3\delta\eta_1^2 .
    \end{align}
    Equivalently,
    \begin{align}
    \label{eq:Yang's_Descent_Lemma_Norm_LHS}
        \|V_t w_t\|
        &\leq \frac{4}{\delta\eta_1}\big(F(x_t)w-F(x_{t+1})w\big)
        +\frac{2\alpha_t}{\delta\eta_1}\|(V_t-\nabla F(x_t))w\|^2 \notag\\
        &\quad+\frac{2}{\beta\eta_1}\big(\|w_t-w\|^2-\|w_{t+1}-w\|^2\big)
        +\frac{4}{\eta_1}\big(\rho+\beta\rho^2+3\eta_1^2\big)
        +8\beta\eta_1\|V_t-\nabla F(x_t)\|^2 .
    \end{align}
\end{lem}
\begin{proof}
To this end, for any reference vector $w\in\Delta$, we first estimate the $\{w_t\}$-update:
\begin{align*}
    \|w_{t+1}-w\|^2
    &= \|\Pi_\Delta(w_t-\beta[\gamma_tV_t^\top V_t w_t+\rho w_t])-w\|^2\\
    &\leq \|(w_t-\beta[\gamma_tV_t^\top V_t w_t+\rho w_t])-w\|^2\\
    &= \|w_t-w\|^2-2\beta\langle w_t-w, (\gamma_tV_t^\top V_t+\rho I)w_t\rangle+\beta^2\|(\gamma_tV_t^\top V_t+\rho I)w_t\|^2\\
    &\leq \|w_t-w\|^2-2\beta\langle w_t-w, \gamma_tV_t^\top V_t w_t\rangle-2\beta\langle w_t-w,\rho w_t\rangle+\beta^2\|(\gamma_tV_t^\top V_t+\rho I)w_t\|^2\\
    &\leq \|w_t-w\|^2-2\beta\langle w_t-w, \gamma_tV_t^\top V_t w_t\rangle-2\beta\langle w_t-w,\rho w_t\rangle+2\beta^2\gamma_t^2\|V_t^\top V_t w_t\|^2+2\beta^2\rho^2,
\end{align*}
where in the last step we use $w_t\in\Delta$, and hence $\|w_t\|\leq \|w_t\|_1=1$.\\
\\
Rearrangement of the above yields
\begin{align*}
    -\alpha_t\langle V_t w-V_t w_t, V_t w_t\rangle
    &= \frac{\alpha_t}{2\gamma_t\beta}\cdot 2\beta \langle w_t-w, \gamma_tV_t^\top V_t w_t \rangle \\
    &\leq \frac{\alpha_t}{2\gamma_t\beta}\Big( \|w_t-w\|^2-\|w_{t+1}-w\|^2-2\beta\langle w_t-w,\rho w_t\rangle+2\beta^2\gamma_t^2\|V_t^\top V_t w_t\|^2+2\beta^2\rho^2\Big)\\
    &\leq\frac{\alpha_t}{2\gamma_t\beta}\big(\|w_t-w\|^2-\|w_{t+1}-w\|^2\big)
    +\frac{\alpha_t\rho}{\gamma_t}
    +\alpha_t\gamma_t\beta\|V_t^\top V_t w_t\|^2
    +\frac{\alpha_t\beta\rho^2}{\gamma_t},
\end{align*}
where we use $w_t,w\in\Delta_K$, and thus $-\langle w_t-w,w_t\rangle=\langle w-w_t,w_t\rangle\leq\langle w,w_t\rangle\leq1$.\\
\\
Substituting
\begin{align*}
    \|V_t^\top V_t w_t\|^2
    &=\|(V_t-\nabla F(x_t)+\nabla F(x_t))^\top V_t w_t\|^2\\
    &\leq 2\|(V_t-\nabla F(x_t))^\top V_t w_t\|^2+2\|\nabla F(x_t)^\top V_t w_t\|^2\\
    &\leq 2\|V_t-\nabla F(x_t)\|^2\|V_t w_t\|^2+2\|\nabla F(x_t)\|^2\|V_t w_t\|^2.
\end{align*} into the previous bound yields
\begin{align*}
    -\alpha_t\langle V_t w-V_t w_t, V_t w_t\rangle
    &\leq \frac{\alpha_t}{2\gamma_t\beta}\big(\|w_t-w\|^2-\|w_{t+1}-w\|^2\big)
    +\frac{\alpha_t\rho}{\gamma_t}
    +\frac{\alpha_t\beta\rho^2}{\gamma_t}\notag\\
    &\quad +2\alpha_t\gamma_t\beta\|V_t-\nabla F(x_t)\|^2\|V_t w_t\|^2
    +2\alpha_t\gamma_t\beta\|\nabla F(x_t)\|^2\|V_t w_t\|^2\notag\\
    % \red{[req:\alpha_t=\delta\gamma_t]}
    &= \frac{\delta}{2\beta}\big(\|w_t-w\|^2-\|w_{t+1}-w\|^2\big)
    +\delta\rho
    +\delta\beta\rho^2\notag\\
    &\quad +2\delta\gamma_t^2\beta\|V_t-\nabla F(x_t)\|^2\|V_t w_t\|^2
    +2\delta\gamma_t^2\beta\|\nabla F(x_t)\|^2\|V_t w_t\|^2.
\end{align*}
\noindent Combining the above estimate with the descent inequality for the $x$-update in \eqref{eq:Task_Specific_Descent_Lemma}, and applying $\gamma_t\|V_tw_t\|\leq\eta_1$ and $\beta KM^2\leq1$, we obtain
\begin{align*}
% \label{eq:Yang's_Descent_Lemma}
    F(x_{t+1})w-F(x_t)w
    &\leq-\frac{\eta_1\|V_t w_t\|}{4n_0\ell(M+1)}+\frac{\alpha_t}{2}\|(V_t-\nabla F(x_t))w\|^2+\frac{\delta}{2\beta} (\|w_t-w\|^2-\|w_{t+1}-w\|^2)\notag\\
    % \red{[req: \beta\leq 1/KM^2]}
    &\quad +\delta\rho+\delta\beta\rho^2+2\delta\beta\eta_1^2\|V_t-\nabla F(x_t)\|^2+(1+2)\delta\eta_1^2.
\end{align*}
Moreover, after simple rearrangement, it is now
\begin{align*}
    \frac{\delta\eta_1}{4}\|V_t w_t\|
    &=\frac{\eta_1\|V_t w_t\|}{4n_0\ell(M+1)}\\
    &\leq \big(F(x_t)w-F(x_{t+1})w\big)
    +\frac{\alpha_t}{2}\|(V_t-\nabla F(x_t))w\|^2+\frac{\delta}{2\beta}\big(\|w_t-w\|^2-\|w_{t+1}-w\|^2\big)
    +\delta\rho+\delta\beta\rho^2\\
    &\quad +2\delta\beta\eta_1^2\|V_t-\nabla F(x_t)\|^2
    +(1+2)\delta\eta_1^2,
\end{align*}
and equivalently,
\begin{align*}
% \label{eq:Yang's_Descent_Lemma_Norm_LHS}
    \|V_t w_t\|
    &\leq \frac{4}{\delta\eta_1}\big(F(x_t)w-F(x_{t+1})w\big)
    +\frac{2\alpha_t}{\delta\eta_1}\|(V_t-\nabla F(x_t))w\|^2\notag\\
    &\quad +\frac{2}{\beta\eta_1}\big(\|w_t-w\|^2-\|w_{t+1}-w\|^2\big)
    +\frac{4}{\eta_1}\big(\rho+\beta\rho^2+3\eta_1^2\big)+8\beta\eta_1\|V_t-\nabla F(x_t)\|^2
\end{align*}
\end{proof}

\subsection{Bias Bound via Variance-Reduced Estimation}
In this section, we analyze the proposed variance-reduced multi-gradient estimate, which extends SPIDER \citep{Fang_SPIDER} to MOO setting. We follow the notation introduced in Appendix~\ref{app:matrix_vr_multigrad_tracking}.

\begin{prop}[Conditional second-moment decomposition over a sub-path]\label{prop:Conditional_second-moment decomposition_over_a_sub-path}
Fix any deterministic \(w\in\Delta_K\), and assume the anchor error and all increments below are square integrable. Suppose that for every \(\nu\in\{t-s+1,\dots,t\}\),
\begin{align*}
    \mathbb E\!\left[
        \tilde Q(x_\nu;\xi_{\nu+1})-\tilde Q(x_{\nu-1};\xi_{\nu+1})
        \,\middle|\,\mathcal F_\nu
    \right]
    =
    Q(x_\nu)-Q(x_{\nu-1}).
\end{align*}
Define
\begin{align*}
    \Delta_{Q,\nu}
    :=
    \tilde Q(x_\nu;\xi_{\nu+1})-\tilde Q(x_{\nu-1};\xi_{\nu+1})
    -\bigl(Q(x_\nu)-Q(x_{\nu-1})\bigr),
    \qquad \nu=t-s+1,\dots,t,
\end{align*} and naturally
\begin{align*}
    \bigl(V_t-Q(x_t)\bigr)w
    =
    \bigl(V_{t-s}-Q(x_{t-s})\bigr)w+\sum_{\nu=t-s+1}^{t}\Delta_{Q,\nu}w.
\end{align*}
Then
\begin{align}
    \mathbb E\!\left[
        \left\|
            \bigl(V_t-Q(x_t)\bigr)w
        \right\|^2
        \,\middle|\,
        \mathcal F_{t-s+1}
    \right]
    &=
    \left\|
        \bigl(V_{t-s}-Q(x_{t-s})\bigr)w
    \right\|^2
    +
    \sum_{\nu=t-s+1}^{t}
    \mathbb E\!\left[
        \|\Delta_{Q,\nu}w\|^2
        \,\middle|\,
        \mathcal F_{t-s+1}
    \right].
    \label{eq:subpath-conditional-second-moment}
\end{align}
\end{prop}

\begin{proof}
By the assumption and the \(\mathcal F_\nu\)-measurability of \(x_{\nu-1}\) and \(x_\nu\), we have
\begin{align*}
    \mathbb E[\Delta_{Q,\nu}\mid \mathcal F_\nu]=0,
    \qquad \nu=t-s+1,\dots,t.
\end{align*}
Hence, by the tower property and the inclusion \(\mathcal F_{t-s+1}\subseteq \mathcal F_\nu\),
\begin{align*}
    \mathbb E[\Delta_{Q,\nu}\mid \mathcal F_{t-s+1}]
    =
    \mathbb E\!\left[
        \mathbb E[\Delta_{Q,\nu}\mid \mathcal F_\nu]
        \,\middle|\,
        \mathcal F_{t-s+1}
    \right]
    =0.
\end{align*}
Therefore, by $\bigl(V_t-Q(x_t)\bigr)w=\bigl(V_{t-s}-Q(x_{t-s})\bigr)w+\sum_{\nu=t-s+1}^{t}\Delta_{Q,\nu}w,$ we obtain
\begin{align*}
    \mathbb E\!\left[
        \left\|
            \bigl(V_t-Q(x_t)\bigr)w
        \right\|^2
        \,\middle|\,
        \mathcal F_{t-s+1}
    \right]&=
    \mathbb E\!\left[
        \left\|
            \bigl(V_{t-s}-Q(x_{t-s})\bigr)w+\sum_{\nu=t-s+1}^{t}\Delta_{Q,\nu}w
        \right\|^2
        \,\middle|\,
        \mathcal F_{t-s+1}
    \right]\\
    &=
    \left\|
        \bigl(V_{t-s}-Q(x_{t-s})\bigr)w
    \right\|^2
    +\sum_{\nu=t-s+1}^{t}
    \mathbb E\!\left[
        \|\Delta_{Q,\nu}w\|^2
        \,\middle|\,
        \mathcal F_{t-s+1}
    \right]\\
    &\quad
    +2\sum_{\nu=t-s+1}^{t}
    \mathbb E\!\left[
        \left\langle
            \bigl(V_{t-s}-Q(x_{t-s})\bigr)w,\,
            \Delta_{Q,\nu}w
        \right\rangle
        \,\middle|\,
        \mathcal F_{t-s+1}
    \right]\\
    &\quad
    +2\sum_{t-s+1\le i<j\le t}
    \mathbb E\!\left[
        \langle \Delta_{Q,i}w,\Delta_{Q,j}w\rangle
        \,\middle|\,
        \mathcal F_{t-s+1}
    \right].
\end{align*}
All the cross terms vanish, because of 
\begin{enumerate}
    \item for each \(\nu=t-s+1,\dots,t\), since \(\bigl(V_{t-s}-Q(x_{t-s})\bigr)w\) is \(\mathcal F_{t-s+1}\)-measurable,
        \begin{align*}
            \mathbb E\!\left[
                \left\langle
                    \bigl(V_{t-s}-Q(x_{t-s})\bigr)w,\,
                    \Delta_{Q,\nu}w
                \right\rangle
                \,\middle|\,
                \mathcal F_{t-s+1}
            \right]
            &=
            \left\langle
                \bigl(V_{t-s}-Q(x_{t-s})\bigr)w,\,
                \mathbb E[\Delta_{Q,\nu}w\mid \mathcal F_{t-s+1}]
            \right\rangle
            =0.
        \end{align*}
    \item for \(t-s+1\le i<j\le t\), since \(\Delta_{Q,i}w\) is \(\mathcal F_j\)-measurable,
        \begin{align*}
            \mathbb E\!\left[
                \langle \Delta_{Q,i}w,\Delta_{Q,j}w\rangle
                \,\middle|\,
                \mathcal F_{t-s+1}
            \right]
            =
            \mathbb E\!\left[
                \left\langle
                    \Delta_{Q,i}w,\,
                    \mathbb E[\Delta_{Q,j}w\mid \mathcal F_j]
                \right\rangle
                \,\middle|\,
                \mathcal F_{t-s+1}
            \right]
            =0.
        \end{align*}
\end{enumerate}
Substituting these into the above expansion yields
\begin{align*}
    \mathbb E\!\left[
        \left\|
            \bigl(V_t-Q(x_t)\bigr)w
        \right\|^2
        \,\middle|\,
        \mathcal F_{t-s+1}
    \right]
    &=
    \left\|
        \bigl(V_{t-s}-Q(x_{t-s})\bigr)w
    \right\|^2
    +
    \sum_{\nu=t-s+1}^{t}
    \mathbb E\!\left[
        \|\Delta_{Q,\nu}w\|^2
        \,\middle|\,
        \mathcal F_{t-s+1}
    \right],
\end{align*}
which proves \eqref{eq:subpath-conditional-second-moment}.
\end{proof}

\begin{lem}\label{lem:Re-SPIDER_lemma_1}
Suppose that

1) for every \(\nu\in[t]\),
\begin{align*}
    \mathbb E\!\left[\tilde Q(x_\nu;\xi_{\nu+1})-\tilde Q(x_{\nu-1};\xi_{\nu+1})\mid\mathcal F_\nu\right]
    =Q(x_\nu)-Q(x_{\nu-1});
\end{align*}

2) for \(\tilde Q(x_t;\xi_{t+1}):=\{(\tilde{q}^1(x_t;\xi_{t+1}),\ldots,\tilde q^K(x_t;\xi_{t+1}))\}_{t=0}^\infty\), there exists a constant \(L\) such that 
\begin{align*}
    \mathbb E_\xi\|\tilde q^k(x;\xi)-\tilde q^k(y;\xi)\|^2\le L^2\|x-y\|^2,
    \qquad \forall x,y\in\mathcal X,\,\forall k\in[K];
\end{align*}

3) there exists a constant \(r_1\) such that
\begin{align*}
    \|x_\nu-x_{\nu-1}\|\le r_1,\qquad \forall \nu\in[t].
\end{align*}

\noindent At each iteration \(\nu\), draw a fresh minibatch \(S_{*,\nu}\) of \(m\) independent samples, independently of \(\mathcal F_\nu\). Use this same minibatch at both endpoints. For a generic batch \(S\), define
\begin{align*}
    \tilde Q(x_t;S):=\frac{1}{|S|}\sum_{\xi\in S}\tilde Q(x_t;\xi).
\end{align*}
Consider the recursive estimator
\begin{align*}
    V_\nu:=V_{\nu-1}+\tilde Q(x_\nu;S_{*,\nu})-\tilde Q(x_{\nu-1};S_{*,\nu}),\qquad \nu\in[t].
\end{align*}
For the one-step formulas below, write \(S_*:=S_{*,t}\), so \(|S_*|=m\). Assuming square integrability of the initial error, for any deterministic \(w\in\Delta_K\),
\begin{align}
    \mathbb E[\|(V_t-Q(x_t))w\|^2\mid\mathcal F_t]
    &\le \frac{L^2r_1^2}{|S_*|}+\|(V_{t-1}-Q(x_{t-1}))w\|^2,\\
    \mathbb E[\|(V_t-Q(x_t))w\|^2\mid\mathcal F_0]
    &\le \frac{tL^2r_1^2}{|S_*|}+\mathbb E[\|(V_0-Q(x_0))w\|^2\mid\mathcal F_0].
\end{align}
\end{lem}

\begin{proof}
First note that
\begin{align*}
    V_t-Q(x_t)
    =
    V_{t-1}-Q(x_{t-1})
    +\Big(\tilde Q(x_t;S_*)-\tilde Q(x_{t-1};S_*)-(Q(x_t)-Q(x_{t-1}))\Big).
\end{align*}
Hence, applying Prop. \ref{prop:Conditional_second-moment decomposition_over_a_sub-path} by taking $s=1$, we obtain
\begin{align*}
    \mathbb E[\|(V_t-Q(x_t))w\|^2\mid\mathcal F_t]
    &=
    \|(V_{t-1}-Q(x_{t-1}))w\|^2 \\
    &\quad +
    \mathbb E\!\left[
        \|(\tilde Q(x_t;S_*)-\tilde Q(x_{t-1};S_*)-(Q(x_t)-Q(x_{t-1})))w\|^2
        \mid\mathcal F_t
    \right].
\end{align*}
For the second term,
\begin{align*}
    &\mathbb E\!\left[
        \|(\tilde Q(x_t;S_*)-\tilde Q(x_{t-1};S_*)-(Q(x_t)-Q(x_{t-1})))w\|^2
        \mid\mathcal F_t
    \right]\\
    &\le \frac{1}{|S_*|}
    \mathbb E_\xi\|(\tilde Q(x_t;\xi)-\tilde Q(x_{t-1};\xi))w\|^2\\
    &\le \frac{1}{|S_*|}
    \mathbb E_\xi\Big[\sum_{k\in[K]}\|\tilde q^k(x_t;\xi)-\tilde q^k(x_{t-1};\xi)\|^2w^k\Big]\\
    &\le \frac{L^2}{|S_*|}\|x_t-x_{t-1}\|^2
    \le \frac{L^2r_1^2}{|S_*|}.
\end{align*}
Therefore,
\begin{align*}
    \mathbb E[\|(V_t-Q(x_t))w\|^2\mid\mathcal F_t]
    \le \frac{L^2r_1^2}{|S_*|}+\|(V_{t-1}-Q(x_{t-1}))w\|^2.
\end{align*}
Iterating this inequality and using the tower property gives
\begin{align*}
    \mathbb E[\|(V_t-Q(x_t))w\|^2\mid\mathcal F_0]
    \le \frac{tL^2r_1^2}{|S_*|}+\mathbb E[\|(V_0-Q(x_0))w\|^2\mid\mathcal F_0].
\end{align*}
\end{proof}

\begin{lem}\label{lem:Re-SPIDER_lemma_2}
Set the parameters as above. For \(0\leq t<T\), let
\(b:=q\lfloor t/q\rfloor\) be the deterministic refresh time of the block
containing \(t\). With \(I_t=\mathbf1_{\{t\leq\tau\}}\), for every \(k\in[K]\),
\begin{align}
    \mathbb E[I_t\|e_t^k\|^2\mid\mathcal F_b]
    &\leq I_b\left(\frac{\sigma^2}{S_1}
          +\frac{(t-b)L^2r_1^2}{S_2}\right)
    \leq I_b\eta_1^2.
    \label{eq:localized_coordinate_moment}
\end{align}
Consequently, for every deterministic \(w\in\Delta_K\),
\begin{align}
    \mathbb E[I_t\|E_tw\|^2]&\leq\eta_1^2,
    \label{eq:localized_fixed_weight_moment}\\
    \mathbb E[I_t\|E_t\|_{\mathrm{op}}^2]
    &\leq\mathbb E[I_t\|E_t\|_F^2]\leq K\eta_1^2.
    \label{eq:localized_matrix_moment}
\end{align}
\end{lem}

\begin{proof}
At the refresh iteration \(b\), \(I_b\) is known before drawing the fresh
minibatch. Independence and Assumption~\ref{asm:stochatic_standard} give
\begin{align*}
    \mathbb E[I_b\|e_b^k\|^2\mid\mathcal F_b]
    \leq I_b\frac{\sigma^2}{S_1}.
\end{align*}
At a non-refresh iteration, write \(e_t^k=e_{t-1}^k+D_t^k\), where
\begin{align*}
    D_t^k
    &:=\frac1{S_2}\sum_{j=1}^{S_2}
       \bigl(\nabla f^k(x_t;\xi_{t+1,j})
             -\nabla f^k(x_{t-1};\xi_{t+1,j})\bigr)\\
    &\qquad-\bigl(\nabla f^k(x_t)-\nabla f^k(x_{t-1})\bigr).
\end{align*}
Conditionally on \(\mathcal F_t\), this centered increment has mean zero.
On \(\{I_t=1\}\), Assumption~\ref{asm:average_smooth}, the gradient bound
at \(x_t\), and the clipped displacement bound imply
\begin{align*}
    \mathbb E[\|D_t^k\|^2\mid\mathcal F_t]
    &\leq \frac{g(\|\nabla f^k(x_t)\|)^2}{S_2}
                  \|x_t-x_{t-1}\|^2
     \leq\frac{L^2r_1^2}{S_2}.
\end{align*}
Since \(I_t\) and \(e_{t-1}^k\) are \(\mathcal F_t\)-measurable, the cross
term vanishes after multiplication by \(I_t\). Thus
\begin{align*}
    \mathbb E[I_t\|e_t^k\|^2\mid\mathcal F_b]
    &=\mathbb E[I_t\|e_{t-1}^k\|^2\mid\mathcal F_b]
       +\mathbb E[I_t\|D_t^k\|^2\mid\mathcal F_b]\\
    &\leq\mathbb E[I_{t-1}\|e_{t-1}^k\|^2\mid\mathcal F_b]
       +I_b\frac{L^2r_1^2}{S_2},
\end{align*}
where \(I_t\leq I_{t-1}\leq I_b\).
Induction and the batch-size inequalities prove
\eqref{eq:localized_coordinate_moment}. This argument only uses localized
second moments and does not require a second-moment bound for the
unrestricted process after stopping.
Taking total expectation and using convexity, for deterministic \(w\),
\begin{align*}
    \mathbb E[I_t\|E_tw\|^2]
    \leq\sum_{k=1}^K w^k\mathbb E[I_t\|e_t^k\|^2]
    \leq\eta_1^2.
\end{align*}
Finally,
\begin{align*}
    \|E_t\|_{\mathrm{op}}^2\leq\|E_t\|_F^2
    =\sum_{k=1}^K\|e_t^k\|^2
\end{align*}
gives \eqref{eq:localized_matrix_moment}. No independence between objective
columns is needed. For adaptive \(w_t\), we use the matrix bound, giving
\(\mathbb E[I_t\|E_tw_t\|^2]\leq K\eta_1^2\), rather than applying the
deterministic-\(w\) bound to \(w_t\).
\end{proof}

\section{Proof of the Final Convergence Guarantee}
\label{app:proof_final_convergence}
In this section, we complete the proof of Theorem~\ref{thm:SPIDER-Double-Clip_MGDA} under the parameter choices and settings specified at the beginning of the Section~\ref{app:clipvr_mgda_technical_lemmas}. The proof consists of three parts: deriving the sample-complexity bound, controlling the stopping-time event, and obtaining the final high-probability convergence result. Recall the Theorem~\ref{thm:SPIDER-Double-Clip_MGDA}:
\spiderdoubleclipmgda*

\subsection{Sample Complexity}
From the \eqref{eq:Yang's_Descent_Lemma_Norm_LHS}, we have the basic inequality
\begin{align} \label{eq:Yang's_Descent_Lemma_Norm_LHS_B}
    \|V_t w_t\|
    &\leq \frac{4}{\delta\eta_1}\big(F(x_t)w-F(x_{t+1})w\big)
    +\frac{2\alpha_t}{\delta\eta_1}\|(V_t-\nabla F(x_t))w\|^2\notag\\
    &\quad +\frac{2}{\beta\eta_1}\big(\|w_t-w\|^2-\|w_{t+1}-w\|^2\big)
    +\frac{4}{\eta_1}\big(\rho+\beta\rho^2\big)+8\beta\eta_1\|V_t-\nabla F(x_t)\|^2+12\eta_1.
\end{align}
Therefore, taking telescopic sum for $t=0,...\tau-1$, where $\tau\leq T$, we obtain
\begin{align*}
    \sum_{t=0}^{\tau-1}\|V_tw_t\|
    &\leq (F(x_0)-F(x_\tau))w\cdot\frac{4}{\delta\eta_1}+\sum_{t=0}^{\tau-1}\frac{2\alpha_t}{\delta\eta_1}\|(V_t-\nabla F(x_t))w\|^2\\
    &\quad +(\frac{1}{\beta}+\rho\tau+\beta\rho^2\tau)\cdot \frac{4}{\eta_1}+\sum_{t=0}^{\tau-1}8\beta\eta_1\|V_t-\nabla F(x_t)\|^2+12\eta_1\tau\\
    &\leq (F(x_0)-F(x_\tau))w\cdot\frac{4}{\delta\eta_1}+\sum_{t=0}^{\tau-1}\frac{1}{\eta_1}\|(V_t-\nabla F(x_t))w\|^2\\
    % \red{[req: \rho\leq\eta_1^2,\rho\leq \sqrt{\eta_1^2/\beta} ]}
    &\quad +(\frac{1}{\beta}+\eta_1^2\tau+\eta_1^2\tau)\cdot \frac{4}{\eta_1}+\sum_{t=0}^{\tau-1}8\beta\eta_1\|V_t-\nabla F(x_t)\|^2+12\eta_1\tau,
\end{align*}
where the last inequality follows from $\alpha_t\leq\frac{1}{2n_0\ell(M+1)}=\delta/2$ and the choice of $\rho$. \\
\\
Multiplying both sides by $1/T$, we obtain 
\begin{align*}
    \frac{1}{T} \sum_{t=0}^{\tau-1}\|V_tw_t\|&\leq (F(x_0)-F(x_\tau))w\cdot\frac{4}{\delta\eta_1 T}+\frac{1}{\eta_1 T}\sum_{t=0}^{\tau-1}\|(V_t-\nabla F(x_t))w\|^2\\
    &\quad +(\frac{1}{\beta T}+\eta_1^2+\eta_1^2)\cdot \frac{4}{\eta_1}+\frac{1}{T}\sum_{t=0}^{\tau-1}8\beta\eta_1\|V_t-\nabla F(x_t)\|^2+12\eta_1\\
    &\leq \eta_1+\frac{1}{\eta_1 T}\sum_{t=0}^{\tau-1}\|(V_t-\nabla F(x_t))w\|^2\\
    &\quad +(\eta_1+4\eta_1+4\eta_1)+\frac{1}{T}\sum_{t=0}^{\tau-1}8\beta\eta_1\|V_t-\nabla F(x_t)\|^2+12\eta_1\\
    &= \frac{1}{\eta_1 T}\sum_{t=0}^{\tau-1}\|(V_t-\nabla F(x_t))w\|^2+\frac{1}{T}\sum_{t=0}^{\tau-1}\beta\|V_t-\nabla F(x_t)\|^2\cdot 8\eta_1+22\eta_1,
\end{align*}
where the second inequality uses $(F(x_0)-F(x_\tau))w\leq F_{init}=D$ and the deterministic horizon chosen above, which gives $4D/(\delta\eta_1T)\leq\eta_1$ and $4/(\beta\eta_1T)\leq\eta_1$.\\
\\ 
Taking total expectation, the random stopping limit must remain inside
the expectation. For every nonnegative \(X_t\),
\begin{align*}
    \mathbb E\left[\sum_{t=0}^{\tau-1}X_t\right]
    =\sum_{t=0}^{T-1}\mathbb E[\mathbf1_{\{t<\tau\}}X_t].
\end{align*}
Since \(\mathbf1_{\{t<\tau\}}\leq I_t\), Lemma~\ref{lem:Re-SPIDER_lemma_2}
therefore gives, for any deterministic reference \(w\in\Delta_K\),
\begin{align}\label{eq:Alg1_ieration_complexity}
    \mathbb E\left[\frac1T\sum_{t=0}^{\tau-1}\|V_tw_t\|\right]
    &\leq \frac1{\eta_1T}\sum_{t=0}^{T-1}
          \mathbb E[\mathbf1_{\{t<\tau\}}\|E_tw\|^2]\notag\\
    &\quad+\frac{8\beta\eta_1}{T}\sum_{t=0}^{T-1}
          \mathbb E[\mathbf1_{\{t<\tau\}}\|E_t\|_{\mathrm{op}}^2]
          +22\eta_1\notag\\
    &\leq\eta_1+8\beta K\eta_1^3+22\eta_1
     \leq31\eta_1=J_1\eta_1.
\end{align}
Here we used \(\beta K\eta_1^2\leq1\).
Finally, taking
\(T=\lfloor(4F_{init}/\delta+4/\beta)\eta_1^{-2}\rfloor+1\),
and counting one evaluation of one objective gradient as one oracle call,
the full \(T\)-iteration run uses at most
\begin{align*}
    N_{\rm grad}
    &\leq K\left(\left\lceil\frac Tq\right\rceil S_1+2TS_2\right)\\
    &\leq K(3TS_2+S_1)
     =O(\eta_1^{-3})=O(\epsilon^{-3}),
\end{align*}
where \(S_1\leq qS_2\), and the two evaluations in each SPIDER difference
are both counted. The last order holds with \(K,\theta,\sigma,F_{init}\)
and the smoothness data fixed; their dependence is specified by the
explicit parameter choices above.
We remain the final iteration complexity result to the next section.
\subsection{Stopping Time and Convergence}
Recall that, for some constant $F>0$, we define the stopping time as:
\begin{align*}
    \tau_1&:=\min\{t\mid \exists k\in[K], f^k(x_{t+1})-f^{k,*}>F\}\land T,\\
    \tau_2&:=\min\{t\mid \exists k\in[K],\|v^k_t-\nabla f^k(x_t)\|\geq H_1\}\land T,\\
    \tau&:=\min\{\tau_1,\tau_2\}.
\end{align*}
In this section, for a small probability $\theta\in (0,1)$, we prove the following two claims one by one:
\begin{itemize}
    \item \textbf{Claim 1 }: event $\{\tau<T\}$ is a small-probability stopping event.
    \item \textbf{Claim 2 }: event $\{\frac{1}{T}\sum_{t=0}^{T-1}\|\nabla F(x_t)w_t\|\leq \epsilon\}$ happens with high probability $1-\theta$.
\end{itemize}
\subsubsection{Claim 1 : The Small-probability Stopping Event}
We claim the event $\{\tau<T\}$ is with small probability. To begin with, taking the event decomposition gives us two events to consider:
\begin{align*}
    \{\tau<T\}=\{\tau=\tau_2,\tau<T\}\sqcup\{\tau=\tau_1,\tau\neq\tau_2,\tau<T\}
    =\{\tau=\tau_2,\tau<T\}\sqcup\{\tau=\tau_1,\tau<\tau_2,\tau<T\}..
\end{align*}
\paragraph{We first consider the likelihood of the first event.}
On \(\{\tau=\tau_2<T\}\), at least one \(k\) satisfies
\(\|e_\tau^k\|\geq H_1\), and \(I_\tau=1\).
Consequently, the union bound and Markov's inequality give
\begin{align*}
    \mathbb P(\tau=\tau_2<T)
    &\leq\sum_{t=0}^{T-1}\sum_{k=1}^K
        \mathbb P(t\leq\tau,\ \|e_t^k\|\geq H_1)\\
    &\leq\frac1{H_1^2}\sum_{t=0}^{T-1}\sum_{k=1}^K
        \mathbb E[I_t\|e_t^k\|^2]
     \leq\frac{KT\eta_1^2}{H_1^2}
     =\frac{\theta}{8}.
\end{align*}
The localized bound in Lemma~\ref{lem:Re-SPIDER_lemma_2} includes the first
crossing sample, as well as ties between \(\tau_1\) and \(\tau_2\).

\paragraph{We now turn to the second event.} Following the standard decomposition trick, we obtain 
\begin{align*}
    \{f^k(x_{t+1})-f^{k,*}>F\}\subseteq\{f^k(x_{t+1})-f^k(x_t)>F/2\}\cup\{f^k(x_{t})-f^{k,*}>F/2\},
\end{align*}
Let \(\mathcal A_1:=\{\tau=\tau_1<\tau_2,\ \tau<T\}\).
The two sub-cases covering this event are
\begin{align*}
    \mathcal E_1&:=\mathcal A_1\cap
       \{\exists k\in[K]:f^k(x_{\tau+1})-f^k(x_\tau)>F/2\},\\
    \mathcal E_2&:=\mathcal A_1\cap
       \{\exists k\in[K]:f^k(x_\tau)-f^{k,*}>F/2\}.
\end{align*}
In particular, \(x_{\tau+1}\) is used only when \(\tau<T\).
The first sub-case has probability $0$. 
On the event $\{\tau=\tau_1,\tau<\tau_2,\tau<T\}$, the estimator error is controlled up to time $\tau$, and the clipped update keeps $x_{\tau+1}$ inside the local neighborhood of $x_\tau$. 
Hence, applying \eqref{eq:Yang's_Descent_Lemma} at $t=\tau$ and dropping all non-positive terms gives, for any $w\in\Delta_K$,
\begin{align*}
    F(x_{\tau+1})w-F(x_\tau)w
    &\leq-\frac{\eta_1\|V_\tau w_\tau\|}{4n_0\ell(M+1)}+\frac{\alpha_\tau}{2}\|(V_\tau-\nabla F(x_\tau))w\|^2+\frac{\delta}{2\beta} (\|w_\tau-w\|^2-\|w_{\tau+1}-w\|^2)\notag\\
    % \red{[req: \beta\leq 1/KM^2]}
    &\quad +\delta\rho+\delta\beta\rho^2+2\delta\beta\eta_1^2\|V_\tau-\nabla F(x_\tau)\|^2+(1+2)\delta\eta_1^2\\
    &\leq\frac{\alpha_\tau}{2}\|(V_\tau-\nabla F(x_\tau))w\|^2+\frac{\delta}{\beta}+\delta\rho+\delta\beta\rho^2+2\delta\beta\eta_1^2\|V_\tau-\nabla F(x_\tau)\|^2+(2+1)\delta\eta_1^2.
\end{align*} Hence, taking stand basis vectors $w=e^k$ for every single $k\in[K]$ generates
\begin{align}\label{eq:Stopping_Time_1}
    f^k(x_{\tau+1})-f^k(x_\tau)
    &\leq \frac{\delta H_1^2}{4}+\frac{\delta}{\beta}
       +\delta\rho+\delta\beta\rho^2
       +2\delta\beta\eta_1^2KH_1^2+3\delta\eta_1^2
       =:B_3\notag\\
    &\leq \frac{18K}{\theta}C+6
     \leq \frac K\theta(72D+96)
     \leq \frac F2.
\end{align}
Indeed, on \(\mathcal A_1\), every \(\|e_\tau^j\|<H_1\), so
\(\|E_\tau\|_{\mathrm{op}}^2\leq\sum_{j=1}^K\|e_\tau^j\|^2\leq KH_1^2\).
The remaining bounds use \eqref{eq:stopping_constant_bounds},
\(H_1^2=8KT\eta_1^2/\theta\), \(0<\eta_1<1\),
\(\rho\leq\eta_1^2\), \(\beta\rho^2\leq\eta_1^2\), and the explicit choice of \(F\).
This proves \(\mathbb P(\mathcal E_1)=0\).

For the second sub-case, we simply consider the cover of $\mathcal{E}_2$:
\begin{align*}
    \mathcal{E}_2':=\{\exists k\in[K]\mid f^k(x_\tau)-f^{k,*}\geq F/2\}\supseteq\mathcal{E}_2.
\end{align*}Starting with the summation of \eqref{eq:Yang's_Descent_Lemma}, we obtain
\begin{align*}
    F(x_{\tau})w-F^*w
    &\leq F(x_0)w-F^*w -\sum_{t=0}^{\tau-1}\frac{\eta_1\|V_tw_t\|}{4n_0\ell(M+1)}+\sum_{t=0}^{\tau-1}\frac{\alpha_t}{2}\|(V_t-\nabla F(x_t))w\|^2\\
    &\quad +\frac{\delta}{\beta}+\delta\rho\tau+\delta\beta\rho^2\tau+\sum_{t=0}^{\tau-1}2\delta\beta\eta_1^2\|V_t-\nabla F(x_t)\|^2+3\delta\eta_1^2\tau.
\end{align*}
Taking total expectation, we keep the random coefficients and stopped sums
inside the expectation until applying \(\alpha_t\leq\delta/2\).
For every deterministic \(w\in\Delta_K\), Lemma~\ref{lem:Re-SPIDER_lemma_2}
and \(\tau\leq T\) yield
\begin{align*}
    \mathbb E[(F(x_\tau)-F^*)w]
    &\leq D+\frac{\delta}{4}\sum_{t=0}^{T-1}
         \mathbb E[\mathbf1_{\{t<\tau\}}\|E_tw\|^2]
         +\frac{\delta}{\beta}+\delta\rho T+\delta\beta\rho^2T\\
    &\quad+2\delta\beta\eta_1^2\sum_{t=0}^{T-1}
         \mathbb E[\mathbf1_{\{t<\tau\}}\|E_t\|_{\mathrm{op}}^2]
         +3\delta T\eta_1^2
         -\frac{\delta\eta_1}{4}
             \mathbb E\left[\sum_{t=0}^{\tau-1}\|V_tw_t\|\right]\\
    &\leq \underbrace{D+\frac{\delta T\eta_1^2}{4}+\frac{\delta}{\beta}
             +\delta\rho T+\delta\beta\rho^2T
             +2\delta\beta KT\eta_1^4+3\delta T\eta_1^2}_{=:\widetilde B_3}\\
    &\quad-\frac{\delta\eta_1}{4}
             \mathbb E\left[\sum_{t=0}^{\tau-1}\|V_tw_t\|\right]
     \leq\widetilde B_3.
\end{align*}
Here \(F^*:=(f^{1,*},\ldots,f^{K,*})\).
By \eqref{eq:stopping_constant_bounds},
\begin{align*}
    \widetilde B_3
    \leq D+1+\frac{29}{4}C
    \leq30D+\frac{149}{4}
    \leq40(D+1)=\frac{\theta F}{8K}.
\end{align*}
Thus, for every single objective $k$, we
\begin{align*}
    \mathbb{P}\Big( f^{k}(x_\tau)-f^{k,*}\geq F/2\Big)=\mathbb{P}\Big( F(x_\tau)e^{k}-F^*e^{k}\ge F/2\Big)\leq\frac{\mathbb{E}[F(x_\tau)e^k-F^*e^k]}{F/2}\leq \theta /(4K),
\end{align*} where $e^{k}$ is the stand basis vector of $k$. Thus, by consider the basic property of measure $\mathbb{P}(\cup_{k\in[K]}A_k)\leq\sum_{k\in[K]}\mathbb{P}(A_k)$, we obtain
\begin{align*}
    \mathbb{P}(\mathcal{E}_2)\leq\mathbb{P}(\mathcal{E}_2')=\mathbb{P}\Big(\exists k\in[K]\mid f^k(x_\tau)-f^{k,*}\geq F/2\Big)\leq \sum_{k\in[K]}\mathbb{P}\Big(f^k(x_\tau)-f^{k,*}\geq F/2\Big)\leq \theta/4.
\end{align*}
Therefore, combining both cases above, it's straightforward to achieve
\begin{align*}
    \mathbb{P}(\tau<T)
    &=\mathbb{P}(\tau=\tau_2,\tau<T)+\mathbb{P}(\tau=\tau_1,\tau\neq\tau_2,\tau<T)\\
    &\leq \mathbb{P}(\tau=\tau_2,\tau<T)+\Big(\mathbb{P}(\mathcal{E}_1)+\mathbb{P}(\mathcal{E}_2)\Big)\\
    &\leq \theta/8+0+\theta/4\leq \theta/2,
\end{align*} which concludes that $\{\tau<T\}$ is a small-probability stopping event by taking a sufficiently small $\theta$ as probability.

\subsubsection{Claim 2 : The High probability of Convergence}
In this section, we will prove our claim 2, as well the convergence result holds with high probability. For brevity, let's define
\begin{align*}
    A:=\left\{\frac{1}{T}\sum_{t=0}^{T-1}\|\nabla F(x_t)w_t\|\leq \epsilon\right\},\qquad
    B:=\{\tau=T\}.
\end{align*} and from basic probability we have
    \[
    \mathbb{P}(A)=1-\mathbb{P}(A^c)= 1-\mathbb{P}(A^c\cap B)-\mathbb{P}(A^c\cap B^c )\geq 1-\mathbb{P}(A^c\cap B)-\mathbb{P}(B^c).
    \]
By the stopping-time argument established previously,
\begin{align*}
    \mathbb{P}(B^c)=\mathbb{P}(\tau<T)\leq \frac{\theta}{2}.
\end{align*}
It remains to upper bound \(\mathbb{P}(A^c\cap B)\). On the event \(B=\{\tau=T\}\), we notice $\sum_{t=0}^{T-1}\|\nabla F(x_t)w_t\|= \sum_{t=0}^{\tau-1}\|\nabla F(x_t)w_t\|$ and the triangle inequality gives us $\frac{1}{T}\sum_{t=0}^{\tau-1}\|\nabla F(x_t)w_t\|\leq\frac{1}{T}\sum_{t=0}^{\tau-1}\|V_tw_t\|+\frac{1}{T}\sum_{t=0}^{\tau-1}\|(V_t-\nabla F(x_t))w_t\|$, and then we obtain 
\begin{align*}
    A^c\cap B
    &=\left\{\frac{1}{T}\sum_{t=0}^{T-1}\|\nabla F(x_t)w_t\|>\epsilon
    \right\}\cap B\\
    &\subseteq\left\{\frac{1}{T}\sum_{t=0}^{\tau-1}\|\nabla F(x_t)w_t\|>\epsilon
    \right\}\\
    &\subseteq \left\{\frac{1}{T}\sum_{t=0}^{\tau-1}\|V_tw_t\|+\frac{1}{T}\sum_{t=0}^{\tau-1}\|(V_t-\nabla F(x_t))w_t\|>\epsilon\right\}\\
    &\subseteq \left\{\frac{1}{T}\sum_{t=0}^{\tau-1}\|V_tw_t\|> \epsilon/2\right\}\cup \left\{\frac{1}{T}\sum_{t=0}^{\tau-1}\|(V_t-\nabla F(x_t))w_t\|>\epsilon/2\right\},
\end{align*} where in the last decomposition, we employ the standard threshold decomposition that \(X+Y>\epsilon\) implies \(X>\epsilon/2\) or \(Y>\epsilon/2\). Therefore, it holds that
\begin{align*}
    \mathbb{P}(A^c\cap B)
    &\leq\mathbb{P}\left(\frac{1}{T}\sum_{t=0}^{\tau-1}\|V_tw_t\|>\frac{\epsilon}{2}
    \right)+\mathbb{P}\left(\frac{1}{T}\sum_{t=0}^{\tau-1}\|(V_t-\nabla F(x_t))w_t\|>\frac{\epsilon}{2}
    \right).
\end{align*}
To bound the first term, by Markov's inequality and the previously established bound in \eqref{eq:Alg1_ieration_complexity},
    \[
    \mathbb{P}\left(\frac{1}{T}\sum_{t=0}^{\tau-1}\|V_tw_t\|>\frac{\epsilon}{2}\right)\leq\frac{2}{\epsilon}\mathbb{E}\left[\frac{1}{T}\sum_{t=0}^{\tau-1}\|V_tw_t\|\right]\leq\frac{2J_1\eta_1}{\epsilon}.
    \]
For the second term, again by Markov's inequality,
    \[
    \mathbb{P}\left(\frac{1}{T}\sum_{t=0}^{\tau-1}\|(V_t-\nabla F(x_t))w_t\|>\frac{\epsilon}{2}\right)\leq\frac{2}{\epsilon}\mathbb{E}\left[\frac{1}{T}\sum_{t=0}^{\tau-1}\|(V_t-\nabla F(x_t))w_t\|\right].
    \]
Notice \(\|w_t\|_2\leq1\), even though \(w_t\) is adaptive.
Keeping the survival indicator and using Cauchy--Schwarz together with
Lemma~\ref{lem:Re-SPIDER_lemma_2}, we obtain
\begin{align*}
    \mathbb E\left[\frac1T\sum_{t=0}^{\tau-1}\|E_tw_t\|\right]
    &=\frac1T\sum_{t=0}^{T-1}
        \mathbb E[\mathbf1_{\{t<\tau\}}\|E_tw_t\|]\\
    &\leq\frac1T\sum_{t=0}^{T-1}
        \sqrt{\mathbb E[\mathbf1_{\{t<\tau\}}\|E_t\|_F^2]}\\
    &\leq\frac1T\sum_{t=0}^{T-1}
        \sqrt{\mathbb E[I_t\|E_t\|_F^2]}
     \leq\sqrt K\eta_1,
\end{align*}
which directly implies
\[
    \mathbb{P}\left(
    \frac{1}{T}\sum_{t=0}^{\tau-1}\|(V_t-\nabla F(x_t))w_t\|>\frac{\epsilon}{2}
    \right)
    \leq
    \frac{2\sqrt{K}\,\eta_1}{\epsilon}.
\]
By taking $\eta_1,J_1$ as shown, combining the above estimates yields
\[
    \mathbb{P}(A^c\cap B)\leq \frac{2J_1\eta_1}{\epsilon}+\frac{2\sqrt{K}\eta_1}{\epsilon}
    =
    \frac{2(J_1+\sqrt{K})\eta_1}{\epsilon}\leq \theta/2,
\] and thus
\[
    \mathbb{P}(A)\geq 1-\mathbb{P}(A^c\cap B)-\mathbb{P}(B^c)\geq 1-\frac{\theta}{2}-\frac{\theta}{2}=1-\theta.
\]
Consequently, 
\begin{align*}
    \mathbb{P}\left(\frac{1}{T}\sum_{t=0}^{T-1}\|\nabla F(x_t)w_t\|\leq \epsilon\right)\geq 1-\theta,
\end{align*} which completes the proof.

\section{Auxiliary Results}
\subsection{Proof of Proposition \ref{prop:avg_gsmooth_fcn}}
\begin{proof}
    For the first item, we take the non-decreasing of $g$ as well $\ell(u):=g(u+a)$ for fixed non-negative constant $a$ and any $u\geq 0$, which directly gives us
    \begin{align*}
        \mathbb{E}_\xi\|\nabla f^k(x;\xi)-\nabla f^k(y;\xi)\|^2\le g(\|\nabla f^k(x)\|+a)^2\|x-y\|^2= \ell(\|\nabla f^k(x)\|)^2\|x-y\|^2.
    \end{align*} The second inequality can be derived by Jensen's inequality,
    \begin{align*}
        \|\nabla f^k(x)-\nabla f^k(y)\|^2
        &=\|\mathbb{E}_\xi(\nabla f^k(x;\xi)-\nabla f^k(y;\xi))\|^2\\
        &\leq  \mathbb{E}_\xi \|\nabla f^k(x;\xi)-\nabla f^k(y;\xi)\|^2\\
        &\leq g(\|\nabla f^k(x)\|)^2\|x-y\|^2\\
        &\leq \ell(\|\nabla f^k(x)\|)^2\|x-y\|^2.
    \end{align*}
    For the second item, fix any $x\in\mathcal X$ and denote $u:=\|\nabla f^k(x)\|$. By Assumption \ref{asm:average_smooth}, we already have
    \[
    B\!\left(x,\;r\bigl(\|\nabla f^k(x)\|\bigr)\right)\subseteq \mathcal X.
    \]
    It remains to verify the local gradient-difference bound. We first show that the gradient norm is controlled inside a small neighborhood. Let $x_1,x_2\in B\!\left(x,\;r\bigl(\|\nabla f^k(x)\|\bigr)\right)$, thus by the first item,
    \begin{align*}
    \|\nabla f^k(x_1)-\nabla f^k(x)\| \le g\bigl(\|\nabla f^k(x)\|\bigr)\|x_1-x\|\le \ell\bigl(\|\nabla f^k(x)\|\bigr)\,r\bigl(\|\nabla f^k(x)\|\bigr)=a,
    \end{align*} and hence 
    \begin{align*}
        \|\nabla f^k(x_1)\|\le \|\nabla f^k(x)\|+ \|\nabla f^k(x_1)-\nabla f^k(x)\|\leq \|\nabla f^k(x)\|+a=u+a.
    \end{align*} Therefore, using again the first item and the monotonicity of $g$, we obtain
    \begin{align*}
    \|\nabla f^k(x_1)-\nabla f^k(x_2)\|
    &\le g\bigl(\|\nabla f^k(x_1)\|\bigr)\|x_1-x_2\| \\
    &\le g(u+a)\|x_1-x_2\| \\
    &=\ell(u)\|x_1-x_2\| \\
    &=\ell\bigl(\|\nabla f^k(x)\|\bigr)\|x_1-x_2\|.
    \end{align*}
    Thus, $f^k$ is $(r,\ell)$-smooth. The $\ell$-smoothness then follows from Proposition 3.2 in \citet{li_gsmooth}.
\end{proof}

\section{Experiment Detail}\label{app:experiment}
In this section, we provide ablation studies and experimental details for the experiments in the main text.

% compare the proposed \textit{ClipVR-MGDA} with several baselines, including double-sampling MGDA~\citep{qimgda}, MoDo~\citep{MODO}, SDMGrad~\citep{SDMkaiyiJi}, MoCo~\citep{MOCO}, and MOCO+~\citep{heshanSTORM}.

\subsection{Ablation Study}
\label{sec:ablation-study}

Our theoretical analysis of the clipping mechanism shows that it significantly improves training stability in complicated settings while maintaining comparable training speed and final performance, as further demonstrated by the following experiment.

\subsubsection{Step Size}
For the ablation study, we test the following four SPIDER-MGDA variants with different step-size strategies (clipped/fixed), as summarized in Table~\ref{tab:ablation-variants}.

\begin{table}[h]
    \centering
    \caption{SPIDER-MGDA variants used in the ablation study.}
    \label{tab:ablation-variants}
    \begin{tabular}{lcc}
        \toprule
        Models & $\alpha_t$ & $\gamma_t$ \\
        \midrule
        Double clip (ClipVR-MGDA) & clip & clip \\
        Primal clip only & clip & fixed \\
        Dual clip only & fixed & clip \\
        No clip & fixed & fixed \\
        \bottomrule
    \end{tabular}
\end{table}

On the \textit{Multi-MNIST} dataset, the double-clip variant exhibits the lowest cross-seed variability throughout training and the smoothest temporal training trajectories. It is substantially more stable than the no-clip and dual-clip-only variants, and slightly more stable than the primal-clip-only variant, while maintaining comparable final accuracy and loss. The detailed results are reported in Table~\ref{tab:ablation-multimnist}. The first result column reports final performance, while the second and third quantify cross-seed and temporal stability, respectively; lower values indicate greater stability.

\begin{table}[H]
    \centering
    \caption{Ablation results on Multi-MNIST. Lower values indicate greater stability for the cross-seed and temporal stability metrics.}
    \label{tab:ablation-multimnist}
    \setlength{\tabcolsep}{4pt}
    \begin{tabular}{lccc}
        \toprule
        Variant
        & Acc. \%/Loss
        & \shortstack{Cross-seed stability\\Avg. trajectory SD\\(Acc. pp/Loss)}
        & \shortstack{Temporal stability\\mean $|\Delta^2|$\\(Acc. pp/Loss)} \\
        \midrule
        Double-clip
        & $89.869 \pm 1.176$ / $0.3135 \pm 0.0406$
        & $\mathbf{1.263}/\mathbf{0.0351}$
        & $\mathbf{2.967 \pm 0.244}$ / $\mathbf{0.0797 \pm 0.0088}$ \\
        Primal-only
        & $89.822 \pm 0.481$ / $0.3128 \pm 0.0163$
        & $1.329/0.0363$
        & $3.018 \pm 0.491$ / $0.0820 \pm 0.0151$ \\
        Dual-only
        & $89.201 \pm 0.825$ / $0.3320 \pm 0.0241$
        & $3.689/0.1066$
        & $6.020 \pm 1.919$ / $0.1776 \pm 0.0656$ \\
        No-clip
        & $89.849 \pm 0.443$ / $0.3119 \pm 0.0162$
        & $4.027/0.1995$
        & $7.604 \pm 3.488$ / $0.3772 \pm 0.3594$ \\
        \bottomrule
    \end{tabular}
\end{table}

\subsubsection{Clip}
Moreover, we conduct the same test on the Office-31 dataset with different fixed clip terms $c$, denoting $\gamma_t=\min\{\eta/\|d_t\|,c\}$. The results under different choices of $c$ are reported in Table~\ref{tab:ablation-office31}. As $c$ increases, the accuracy and loss performance of the dual-only and no-clip variants deteriorate substantially, while the double-clip variant remains stable. The other metrics further confirm that double clipping improves both cross-seed stability and temporal stability throughout training. Note that the identical Double-clip results across different values of $c$ follow directly from the algorithm, since these values yield the same effective updates. Moreover, it indicates that the double-clip method is less sensitive to the choice of $c$ than the other variants, providing a wider range of practically effective hyperparameter values.

\begin{table}[h]
    \centering
    \caption{Ablation results on Office-31 under different choices of $c$. Lower values indicate greater stability for the cross-seed and temporal stability metrics.}
    \label{tab:ablation-office31}
    \setlength{\tabcolsep}{3pt}
    \begin{tabular}{@{}clccc@{}}
        \toprule
        $c$
        & Variant
        & Acc. \%/Loss
        & \shortstack{Cross-seed stability\\Avg. trajectory SD\\(Acc. pp/Loss)}
        & \shortstack{Temporal stability\\mean $|\Delta^2|$\\(Acc. pp/Loss)} \\
        \midrule

        0.10 & Double-clip
        & $\mathbf{89.09 \pm 0.49}$ / $0.745 \pm 0.005$
        & $\mathbf{1.034}/\mathbf{0.0143}$
        & $1.280 \pm 0.301$ / $0.0202 \pm 0.0034$ \\
        0.10 & Primal-only
        & $87.91 \pm 0.69$ / $0.816 \pm 0.007$
        & $1.104/0.0203$
        & $\mathbf{1.227 \pm 0.280}$ / $\mathbf{0.0176 \pm 0.0032}$ \\
        0.10 & Dual-only
        & $86.00 \pm 1.39$ / $\mathbf{0.666 \pm 0.034}$
        & $1.527/0.0395$
        & $3.186 \pm 0.388$ / $0.0870 \pm 0.0216$ \\
        0.10 & No-clip
        & $83.21 \pm 1.92$ / $0.789 \pm 0.077$
        & $2.925/0.1019$
        & $2.914 \pm 0.987$ / $0.0855 \pm 0.0269$ \\

        \midrule

        0.14 & Double-clip
        & $\mathbf{89.09 \pm 0.49}$ / $\mathbf{0.745 \pm 0.005}$
        & $\mathbf{1.034}/\mathbf{0.0143}$
        & $1.280 \pm 0.301$ / $0.0202 \pm 0.0034$ \\
        0.14 & Primal-only
        & $87.76 \pm 0.46$ / $0.825 \pm 0.006$
        & $1.048/0.0145$
        & $\mathbf{1.208 \pm 0.165}$ / $\mathbf{0.0177 \pm 0.0030}$ \\
        0.14 & Dual-only
        & $83.39 \pm 1.73$ / $0.751 \pm 0.068$
        & $2.892/0.0836$
        & $4.942 \pm 0.812$ / $0.1406 \pm 0.0245$ \\
        0.14 & No-clip
        & $75.84 \pm 3.41$ / $1.018 \pm 0.108$
        & $4.126/0.1181$
        & $6.071 \pm 1.582$ / $0.1468 \pm 0.0263$ \\

        \midrule

        0.20 & Double-clip
        & $\mathbf{89.09 \pm 0.49}$ / $\mathbf{0.745 \pm 0.005}$
        & $1.034/\mathbf{0.0143}$
        & $1.280 \pm 0.301$ / $0.0202 \pm 0.0034$ \\
        0.20 & Primal-only
        & $87.68 \pm 0.52$ / $0.829 \pm 0.007$
        & $\mathbf{0.968}/0.0145$
        & $\mathbf{1.206 \pm 0.306}$ / $\mathbf{0.0175 \pm 0.0030}$ \\
        0.20 & Dual-only
        & $72.42 \pm 6.54$ / $1.093 \pm 0.201$
        & $6.873/0.2327$
        & $8.046 \pm 2.472$ / $0.2327 \pm 0.0906$ \\
        0.20 & No-clip
        & $64.65 \pm 1.59$ / $1.352 \pm 0.058$
        & $4.383/0.1502$
        & $6.981 \pm 2.928$ / $0.2480 \pm 0.1032$ \\

        \midrule

        0.30 & Double-clip
        & $\mathbf{89.09 \pm 0.49}$ / $\mathbf{0.745 \pm 0.005}$
        & $1.034/\mathbf{0.0143}$
        & $\mathbf{1.280 \pm 0.301}$ / $0.0202 \pm 0.0034$ \\
        0.30 & Primal-only
        & $87.44 \pm 0.44$ / $0.848 \pm 0.008$
        & $\mathbf{1.009}/0.0161$
        & $1.284 \pm 0.223$ / $\mathbf{0.0180 \pm 0.0030}$ \\
        0.30 & Dual-only
        & $49.59 \pm 6.46$ / $1.904 \pm 0.235$
        & $6.338/0.3803$
        & $9.928 \pm 1.962$ / $0.4898 \pm 0.1905$ \\
        0.30 & No-clip
        & $39.91 \pm 6.81$ / $2.279 \pm 0.276$
        & $3.231/0.2242$
        & $6.647 \pm 3.168$ / $0.4403 \pm 0.1942$ \\

        \midrule

        0.60 & Double-clip
        & $\mathbf{89.09 \pm 0.49}$ / $\mathbf{0.745 \pm 0.005}$
        & $\mathbf{1.034}/\mathbf{0.0143}$
        & $1.280 \pm 0.301$ / $0.0202 \pm 0.0034$ \\
        0.60 & Primal-only
        & $87.39 \pm 0.86$ / $0.848 \pm 0.010$
        & $1.185/0.0161$
        & $\mathbf{1.216 \pm 0.153}$ / $\mathbf{0.0171 \pm 0.0031}$ \\
        0.60 & Dual-only
        & $25.88 \pm 4.01$ / $3.153 \pm 0.398$
        & $2.386/0.3147$
        & $5.143 \pm 1.293$ / $0.6484 \pm 0.3653$ \\
        0.60 & No-clip
        & $26.63 \pm 4.74$ / $3.009 \pm 0.232$
        & $2.841/0.1904$
        & $4.623 \pm 1.726$ / $0.4952 \pm 0.2090$ \\

        \bottomrule
    \end{tabular}
\end{table}

\subsubsection{Other Hyper-parameters}
We conduct sensitivity tests on different datasets. Again, we simplify the clipping strategy as
\[
    \alpha_t = \delta\gamma_t,
    \qquad
    \gamma_t = \min\{\eta/\|d_t\|,c\}.
\]

Our method shows good robustness to the choices of $\delta$ and $\eta$ on the Multi-MNIST dataset. We first vary $\delta$ while fixing $\eta$ at its default value, and then vary $\eta$ while fixing $\delta$ at its default value. The corresponding sensitivity results are reported in Table~\ref{tab:sensitivity-delta-eta}. As shown, the performance remains nearly unchanged over a broad range around the default values, while only overly small choices lead to noticeable degradation. This indicates that $\delta$ and $\eta$ meaningfully regulate the optimization dynamics but do not require precise tuning.

\begin{table}[t]
    \centering
    \caption{Sensitivity of ClipVR-MGDA to $\delta$ and $\eta$ on Multi-MNIST.}
    \label{tab:sensitivity-delta-eta}
    \begin{tabular}{cc@{\hspace{1.0cm}}cc}
        \toprule
        $\delta$ & Final Acc. (\%)
        & $\eta$ & Final Acc. (\%) \\
        \midrule
        $0.25$ & $89.84 \pm 0.24$
        & $0.00375$ & $90.41 \pm 0.34$ \\
        $0.50$ & $91.47 \pm 0.53$
        & $0.00750$ & $91.46 \pm 0.28$ \\
        $1.00$ & $\mathbf{91.67 \pm 0.36}$
        & $0.01500$ & $91.67 \pm 0.36$ \\
        $2.00$ & $91.65 \pm 0.32$
        & $0.03000$ & $91.49 \pm 0.93$ \\
        $4.00$ & $91.46 \pm 0.21$
        & $0.06000$ & $\mathbf{91.91 \pm 0.77}$ \\
        \bottomrule
    \end{tabular}
\end{table}

\subsubsection{Ablation Configuration.}
The detailed experimental settings for Multi-MNIST and Office-31 are summarized in Tables~\ref{tab:multimnist-exp-details} and~\ref{tab:office31-exp-details}, respectively.

\begin{table}[H]
    \centering
    \caption{Experimental details for Multi-MNIST.}
    \label{tab:multimnist-exp-details}
    \begin{tabular}{lp{0.74\textwidth}}
        \toprule
        Item & Setting \\
        \midrule
        Dataset
        & Multi-MNIST ($64{,}000$ training and $20{,}000$ test samples) \\
        Model
        & HPS with a shared CNN encoder and two task-specific linear heads \\
        Objectives
        & Left- and right-digit classification \\
        Random seeds
        & 5 independent runs \\
        Metric aggregation
        & Uniform average of the two objective-level test metrics \\
        Reported results
        & Mean $\pm$ SD across seeds \\
        Training budget
        & 50 epochs ($25{,}000$ updates and $4{,}600{,}448$ gradient queries per run) \\
        Ablation settings
        & Double-clip, primal-only, dual-only, and no-clip; $c=0.015$ \\
        Cross-seed stability
        & Trajectory average of the pointwise SD across seeds \\
        Temporal stability
        & mean $|\Delta^2|$ along each trajectory, reported as mean $\pm$ SD across seeds \\
        Training
        & Train/test batch sizes $128/256$ and SGD learning rate $0.015$ \\
        Controls
        & Same model, batch sizes, training budget, and non-varied hyperparameters \\
        \bottomrule
    \end{tabular}
\end{table}

\begin{table}[H]
    \centering
    \caption{Experimental details for Office-31.}
    \label{tab:office31-exp-details}
    \begin{tabular}{lp{0.74\textwidth}}
        \toprule
        Item & Setting \\
        \midrule
        Dataset
        & Office-31: Amazon, DSLR, and Webcam \\
        Model
        & HPS with a shared ImageNet-pretrained ResNet-18 and domain-specific linear heads \\
        Random seeds
        & 5 independent runs \\
        Metric aggregation
        & Uniform average of the three domain-level test metrics \\
        Reported results
        & Mean $\pm$ SD across seeds \\
        Training budget
        & 50 epochs ($1{,}300$ updates and $156{,}000$ gradient queries per run) \\
        Ablation settings
        & Double-clip, primal-only, dual-only, and no-clip; $c\in\{0.10,0.14,0.20,0.30,0.60\}$ \\
        Cross-seed stability
        & Trajectory average of the pointwise SD across seeds \\
        Temporal stability
        & mean $|\Delta^2|$ along each trajectory, reported as mean $\pm$ SD across seeds \\
        Training
        & Batch size $64$ and task-head Adam learning rate $10^{-4}$ \\
        \bottomrule
    \end{tabular}
\end{table}

\subsection{Experiment on Multi-MNIST} 
We evaluate the proposed \textit{ClipVR-MGDA} method (Algorithm~\ref{alg:GS-STORM-MGDA}) and the baselines on the Multi-MNIST dataset~\citep{mulitdigitmnist}. 
The main experimental protocol has been described above; the remaining shared settings and algorithm-specific hyperparameters are summarized in Tables~\ref{tab:exp_multi-mnist_query-efficiency-shared}, ~\ref{tab:exp_multi-mnist_query-efficiency-hparams} and ~\ref{tab:multimnist-network}.
\begin{table}[H]
\centering
\caption{Shared experimental settings for the query-efficiency comparison.}
\label{tab:exp_multi-mnist_query-efficiency-shared}
\begin{tabular}{ll}
\toprule
Setting & Value \\
\midrule
Dataset & Generated Multi-MNIST \\
Tasks & Left-digit and right-digit classification \\
Architecture & HPS hard-parameter-sharing network \\
Optimizer & SGD \\
Momentum & 0 \\
Weight decay & 0 \\
Training batch size & 128 \\
Test batch size & 256 \\
Generated image size & $64\times 64$ \\
Digit-pair offset & 5000 \\
Number of seeds & 5 \\
Seeds & $\{0,1,2,3,4\}$ \\
Training horizon & 50 epochs \\
Balanced-gradient logging & Full-gradient logging on shared encoder parameters \\
\bottomrule
\end{tabular}
\end{table}

\begin{table}[H]
\centering
\caption{Algorithm-specific hyperparameters in the query-efficiency comparison.}
\label{tab:exp_multi-mnist_query-efficiency-hparams}
\begin{tabularx}{\linewidth}{llX}
\toprule
Method & Update scale & Algorithm-specific parameters \\
\midrule
MoCo  & $\alpha=0.01$ &
$\beta=0.7$, $\beta_{\sigma}=0.5$, $\gamma=0.1$, $\gamma_{\sigma}=0.5$, $\rho=0$ \\
MoDo  & $\alpha=0.01$ &
$\gamma=3\times 10^{-4}$, $\rho=0.1$ \\
SDMGrad & $\alpha=0.01$ &
$\lambda=1.0$, inner iterations $=20$ \\
MoCo+ & $\approx 10^{-2}$ &
$k=0.03$, $w=0.001$, $\sigma=0.1$, $\gamma=0.003$, $c=150$, $L=5$ \\
Double-sampling MGDA & $\alpha=0.015$ &
$\beta=0.1$, $\rho=0$ \\
\textbf{ClipVR-MGDA (Ours)}  & $\approx 10^{-2}$ &
$q=16$, $S_2=32$, $S_1=512$, $\eta_1=0.015$, $\delta=1$, $\beta=0.3$, $\rho=10^{-4}$ \\
\bottomrule
\end{tabularx}
\end{table}

\begin{table}[H]
\centering
\caption{Neural network architecture used for Multi-MNIST experiments.}
\label{tab:multimnist-network}
\begin{tabular}{lll}
\toprule
Component & Layer & Output dimension \\
\midrule
Input & Generated Multi-MNIST image & $1 \times 64 \times 64$ \\
\midrule
Shared encoder & Conv2d$(1,32,3\times3)$ + BatchNorm + ReLU + MaxPool$(2)$ & $32 \times 32 \times 32$ \\
Shared encoder & Conv2d$(32,64,3\times3)$ + BatchNorm + ReLU + MaxPool$(2)$ & $64 \times 16 \times 16$ \\
Shared encoder & AdaptiveAvgPool$(9\times9)$ + Flatten & $64 \cdot 9 \cdot 9$ \\
Shared encoder & Linear$(64\cdot9\cdot9,128)$ + ReLU & $128$ \\
\midrule
Left-task head & Linear$(128,10)$ & $10$ logits \\
Right-task head & Linear$(128,10)$ & $10$ logits \\
\bottomrule
\end{tabular}
\end{table}

\subsection{Experiment on Synthetic Problems}
\label{app:synthetic_new}

\paragraph{Population objectives.}
We use $K=3$ objectives on $\mathbb R^{20}$. Let $h_j=1+2(j-1)/19$, and set $u_k=R_k(x-a_k)$, where each $R_k$ is orthogonal. The three centers $a_k$ form an equilateral triangle of radius $5$ in a fixed two-dimensional subspace. The subspace and rotations are generated by QR decompositions of Gaussian matrices with geometry seed $20261115$ and are shared by all runs. We consider
\begin{align}
    f^k_{\rm quad}(x)&=\frac12\sum_{j=1}^{20}h_j u_{k,j}^2,
    &f^k_{\psi}(x)&=\frac12\sum_{j=1}^{20}h_j\psi(u_{k,j}),
    \qquad \psi(u)=u^2-u\cos u+\sin u.
    \label{eq:synthetic_populations}
\end{align}
The second problem is nonconvex and not globally $L$-smooth: $\psi''(u)=2+\sin u+u\cos u$ is unbounded and takes negative values. Nevertheless, $\psi'(u)=u(2+\sin u)$ gives
\begin{align*}
    \frac14\|u_k\|^2\leq f^k_{\psi}(x)\leq\frac94\|u_k\|^2,
    \qquad \frac12\|u_k\|\leq\|\nabla f^k_{\psi}(x)\|\leq\frac92\|u_k\|.
\end{align*}
In particular, each population objective is bounded below with $f^{k,*}=0$. For each seed $s\in\{9000,9001,9002,9003,9004\}$, we draw a standard Gaussian vector and normalize it to obtain $\|x_0\|=10$. This initialization is shared across methods and noise levels. The initial objective gaps are uniformly bounded by $\frac94(10+5)^2$.

\paragraph{Unbiased stochastic-gradient oracle.}
For each run, define the fixed reference scale
\begin{align*}
    g_{\rm ref}:=\left(\frac1K\sum_{k=1}^K\|\nabla f^k(x_0)\|^2\right)^{1/2},
    \qquad \nu:=\lambda g_{\rm ref},
    \qquad \lambda\in\{0,1,4,16,32,48,64,128,512\}.
\end{align*}
For each objective and each fresh sample, draw independently
$r_j\in\{-1/\sqrt d,+1/\sqrt d\}$ with equal probabilities,
$\omega\sim\operatorname{Unif}[\sqrt d/2,3\sqrt d/2]$, and
$\phi\sim\operatorname{Unif}[0,2\pi]$, where $d=20$. The oracle is
\begin{align}
    G^k(x;\xi)&=\nabla f^k(x)+z^k(x;\xi),
    &z^k(x;\xi)&=\sqrt2\nu r\sin(\omega r^\top x+\phi).
    \label{eq:synthetic_unbiased_oracle}
\end{align}
This noise is the gradient of the random potential
$-\sqrt2\nu\cos(\omega r^\top x+\phi)/\omega$.
Averaging $B$ independent samples gives $G_B^k(x)$, with
\begin{align*}
    \mathbb E[G_B^k(x)]=\nabla f^k(x),\qquad
    \mathbb E\|G_B^k(x)-\nabla f^k(x)\|^2=\frac{\nu^2}{B}
    \quad\text{for every }x.
\end{align*}
Thus $\lambda$ is a relative single-sample RMS noise amplitude, not a coordinate-wise standard deviation or a curvature perturbation. Each coordinate has noise variance $\nu^2/d$ before batch averaging. There is no positivity truncation of a noisy Hessian, and the population objectives remain unchanged when $\lambda$ varies. The same $(r,\omega,\phi)$ is reused at both endpoints of every recursive gradient difference; the noise at the two endpoints generally differs. Samples are independent across objectives, while all methods use the same sampling law and seed $s+100000$.

For completeness, this oracle also satisfies the mean-square generalized-smoothness condition. The population gradients obey, for both problems,
\begin{align*}
    \|\nabla f^k(x)-\nabla f^k(y)\|
    \leq\left(\frac92+3\|\nabla f^k(x)\|\right)\|x-y\|.
\end{align*}
For the nonconvex problem, this follows by writing the gradient difference using
$\frac12h_j u(2+\sin u)$ and applying $|\sin u-\sin v|\leq|u-v|$ together with $\|u_k\|\leq2\|\nabla f^k(x)\|$.
Moreover,
\begin{align*}
    \mathbb E\|z^k(x;\xi)-z^k(y;\xi)\|^2
    &=2\nu^2\mathbb E[1-\cos(\omega r^\top(x-y))]
      \leq\frac{13\nu^2}{12}\|x-y\|^2.
\end{align*}
The centered noise difference has zero mean, so Assumption~\ref{asm:average_smooth} holds with
$g(s)=\sqrt{(9/2+3s)^2+13\nu^2/12}$.
For any $a>0$, $\ell(s)=g(s+a)$ has the required monotonicity, and
$s^2/(2\ell(2s))$ is non-decreasing and unbounded; the domain-ball condition holds on $\mathbb R^{20}$.
Increasing $\lambda$ therefore increases both the noise variance and the mean-square smoothness bound.

\paragraph{Implementation and comparison protocol.}
All methods optimize the same shared parameter vector using SGD with zero model-update momentum and zero weight decay. There is no additional Adam update. The retained LibMTL-based implementations access the oracle through an autograd surrogate whose forward value is $f^k(x)$ and whose backward gradient is $G_B^k(x)$, while the standalone SDMGrad and MoCo+ implementations receive stochastic gradients directly. The optimization updates do not use numerical population losses for loss-dependent rescaling; these losses are reported separately as evaluation metrics.

MGDA and MoDo use the weighting implementations provided by LibMTL.\footnote{LibMTL commit: \texttt{4336804847\allowbreak eaa5e0b924\allowbreak b743d76bee\allowbreak c7ac3fdc97}.} DS-MGDA uses the double-sampling preference update. MoCo uses raw-gradient EMA tracking and Euclidean simplex projection, replacing the loss-dependent normalization and softmax in the LibMTL version. SDMGrad uses a standalone implementation of the same three-batch direction construction, with warm-started simplex weights and $20$ projected inner updates. For the two independently sampled gradient matrices $G_{1,t},G_{2,t}\in\mathbb R^{K\times d}$, we replace the released cross-Gram normalization by the positive scale
\begin{align*}
    D_t=\frac{\|G_{1,t}\|_F^2+\|G_{2,t}\|_F^2}{2K}+10^{-8},
    \qquad C_t=G_{1,t}G_{2,t}^{\top}/D_t.
\end{align*}
The inner stepsize is $0.25$, and inner momentum is $0.5$, reset at each model update.

The reported MoCo+ is a standalone practical adaptation of the authors' released LibMTL-based implementation\footnote{\url{https://github.com/heshandevaka/MoCo-plus}, commit \texttt{eae344630b2fbf0b141a74585efcd4142f359e84}.}. We correct the previous-gradient cache-name inconsistency and retain rolling same-minibatch pairing, the adaptive stepsize schedule, and the released update ordering. We replace historical-norm sphere rescaling by projection of each tracked objective gradient onto the closed Euclidean ball of radius $L=50$, and cap the preference stepsize as
\begin{align*}
    \gamma_t=\min\left\{10^{-3},\frac{1}{\max\{\|Y_t\|_{\mathrm{op}}^2,10^{-30}\}}\right\}.
\end{align*}
The model direction uses the newly updated tracker and simplex weights with the previously stored model stepsize; the first model step is zero. These adjustments define the evaluated implementation, rather than an unchanged reproduction of the released code or a direct implementation of the paper's algorithm.

Each run has a maximum budget $Q=768{,}000$. One query means one objective-gradient evaluation at one parameter point for one sample. Per update, MGDA and MoCo cost $KB$ queries; DS-MGDA, MoDo, and SDMGrad cost $3KB$; and MoCo+ costs $2KB$. ClipVR-MGDA costs $KS_1$ on refresh iterations and $2KS_2$ otherwise. Both endpoints of a recursive difference are counted, including evaluations on reused samples. An update is performed only if its full cost fits in the remaining budget. Exact population-gradient evaluations used for logging are excluded from the training-query count. We compare query costs, not wall-clock times across the different compute nodes used for these runs.

\paragraph{Parameters and selection.}
Table~\ref{tab:synthetic_hparams} gives the final parameters (rounded for display). A single configuration per method and population is kept fixed across all nine noise levels. The baseline configurations were selected in the initial search and local refinement. ClipVR-MGDA subsequently received a separate, fixed search over $24$ configurations, using noise levels $4$ and $16$: two screening seeds at $192{,}000$ queries, followed by three confirmation seeds at the full budget for the best three new candidates and the incumbent. Selection minimized the mean normalized query-AUC on these confirmation runs. The baseline configurations were held fixed during this follow-up.

Following the implementation audit, the standalone SDMGrad and adapted MoCo+ configurations were calibrated separately. For each method, three candidate configurations were screened on the quadratic problem at noise amplitudes $0$ and $64$, using seed $9000$ and a $192{,}000$-query budget. Selection minimized the arithmetic mean query-AUC over these two conditions. The selected configuration was held fixed across both populations and all nine noise levels. Additional full-budget diagnostic runs used seed $9001$ at noise amplitudes $0,64,512$ without another parameter search. The other five methods retain their archived configurations and results. The final five initialization seeds were reused after earlier aggregate results had been inspected, so these results are an exploratory comparison rather than a new untouched test set or an equal-tuning-budget comparison. No per-noise-level retuning was performed for the high-noise extension.

\begin{table}[htbp]
\centering
\caption{Synthetic-experiment hyperparameters. Entries separated by a slash correspond to quadratic/nonconvex populations. $\alpha_0$ is the fixed primal stepsize, the first nonzero model stepsize for MoCo+, or the maximum primal stepsize for ClipVR-MGDA. $B$ denotes samples per objective per oracle evaluation.}
\label{tab:synthetic_hparams}
% \small
\setlength{\tabcolsep}{4pt}
\begin{tabularx}{\linewidth}{lccX}
\toprule
Method & $\alpha_0$ (quad./nonconvex) & $B$ (quad./nonconvex) & Other parameters \\
\midrule
MGDA & $0.003615/0.001807$ & $32/16$ & No gradient normalization \\
DS-MGDA & $0.002689/0.002689$ & $16/16$ & $\beta=5.1803\times10^{-7}$, $\rho=0$ \\
MoDo & $0.005/0.005$ & $21/21$ & $\gamma=10^{-6}$, $\rho=0$ \\
SDMGrad & $0.005/0.005$ & $32/32$ & $\lambda_{\rm SDM}=1$, $20$ inner iterations, inner stepsize $0.25$, inner momentum $0.5$; positive-trace normalization \\
MoCo & $0.001493/0.001493$ & $16/16$ & $\beta_0=0.179877$, $\gamma_0=0.000313944$; both decay as $t^{-1/2}$, $\rho=0$ \\
MoCo+ & $0.02/0.02$ & $32/32$ & $w_s=1$, $\sigma_s=0.1$, $\gamma_{\max}=10^{-3}$, $b_{\rm ref}=0.4$, $L=50$; ball projection and spectral stepsize cap \\
\textbf{ClipVR-MGDA} & $0.01/0.01$ & $S_1=352,\ S_2=32$ & $q=10$, $\beta=0.0003/0.0009$, $\rho=0$, $\delta=0.02$ \\
\bottomrule
\end{tabularx}
\end{table}
For MoCo+, we configure the released adaptive schedule with
$k_s=\alpha_0(w_s+\sigma_s^2)^{1/3}$ and $c=b_{\rm ref}/\alpha_0^2$,
retaining its update ordering and learning-rate timing.
The schedule parameter $\sigma_s$ is distinct from the actual oracle noise amplitude $\nu$.
For ClipVR-MGDA, with $d_t=V_tw_t$, the implemented clipping is
\begin{align*}
    \gamma_t=\min\left\{\frac12,\frac{2.5}{\|d_t\|}\right\},\qquad
    \alpha_t=0.02\gamma_t
      =\min\left\{0.01,\frac{0.05}{\|d_t\|}\right\}.
\end{align*}
Thus $\alpha_t/\gamma_t=0.02$ throughout each run. The primal update uses the current weight $w_t$, before computing the next simplex weight. These are practical parameter choices, not the explicit accuracy-dependent constants in the theorem.

\paragraph{Metrics and aggregation.}
We compute $r(x)=\min_{w\in\Delta_3}\|\nabla F(x)w\|$ from the exact population gradients, solving the simplex subproblem by enumerating its nonempty supports and checking the optimality conditions. The reported normalized metric is $r(x)/g_{\rm ref}$, whose initial value need not equal one. The underlying residual differs from the algorithm-weight residual in Theorem~\ref{thm:SPIDER-Double-Clip_MGDA}: it satisfies $r(x_t)\leq\|\nabla F(x_t)w_t\|$, with a separate simplex minimization at each evaluation. We also report the mean population loss $\bar f(x)=K^{-1}\sum_k f^k(x)$, which is an auxiliary measure because different Pareto-stationary points can realize different objective trade-offs.

Curves show means and one sample standard deviation over the same five seeds. Recorded checkpoints occur approximately every $Q/100$ queries for the standalone SDMGrad and MoCo+ runs and every $Q/200$ queries for the other methods, with an initial and a final record. For each method and condition, the saved checkpoints are linearly interpolated onto $301$ equally spaced query values from zero to the smallest final query count across its five runs, without smoothing or extrapolation. On logarithmic axes, the lower edge of each standard-deviation band is truncated at the positive axis limit. The query-AUC is computed separately from every actual optimizer update:
\begin{align*}
    \operatorname{AUC}_Q:=\frac1Q\int_0^Q\frac{r(x(q))}{g_{\rm ref}}\,dq,
\end{align*}
where $x(q)$ is held at the previous iterate until the next update has been fully paid for. Any unspent final budget holds the last iterate fixed. Thus the AUC does not use an interpolation of the saved plotting checkpoints. For threshold comparisons, we use a common nominal cadence of $Q/100$ queries: at each nominal query value, we retain the first saved checkpoint at or after it, if available, and remove duplicate selections. No interpolation or extrapolation is used for this selection. A threshold is confirmed when $r(x)/g_{\rm ref}\leq0.2$ at three consecutive retained checkpoints; the reported cost is that of the third checkpoint. Unconfirmed runs are counted as nonattainments within the budget, not assigned an observed convergence time. This criterion does not require all subsequent checkpoints to stay below the threshold.

\begin{figure}[p]
    \centering
    \includegraphics[width=\textwidth]{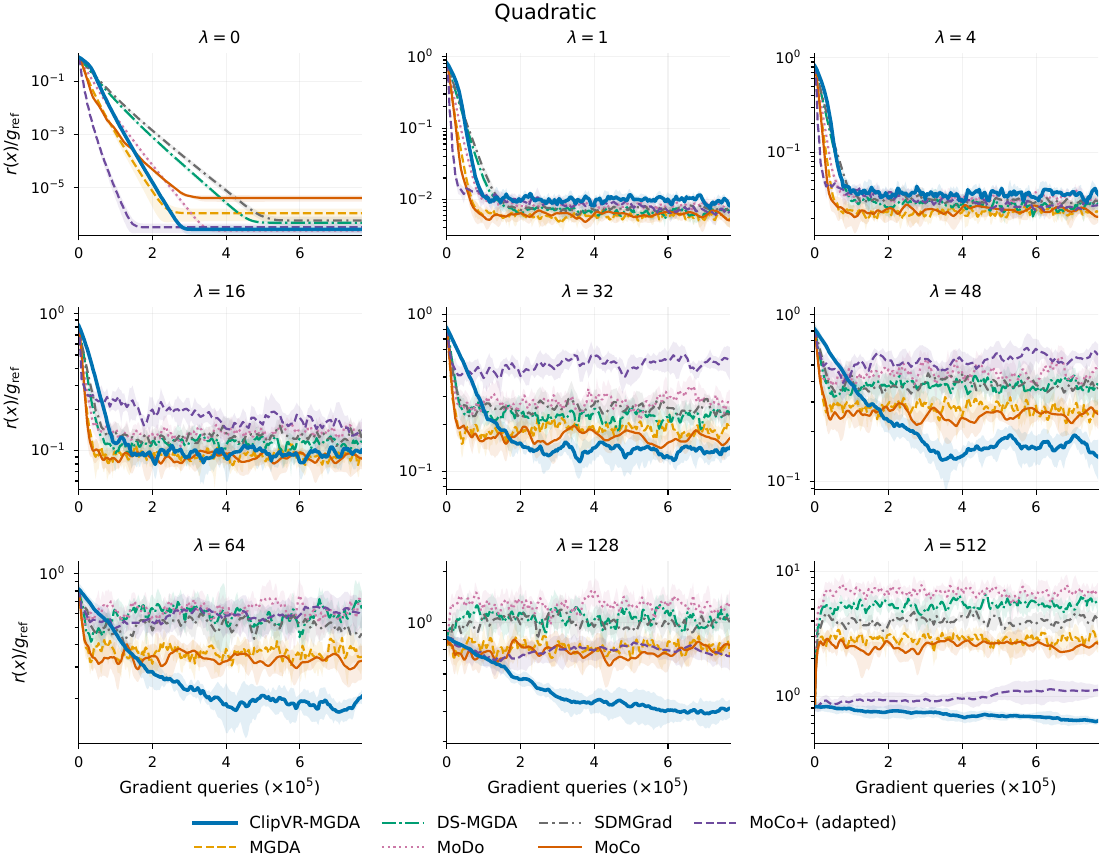}
    \caption{Quadratic population: normalized Pareto residual at all nine relative noise levels. Curves use linear interpolation of the saved checkpoints without smoothing or extrapolation; mean and one sample standard deviation over five seeds.}
    \label{fig:synthetic_all_quad}
\end{figure}

\begin{figure}[p]
    \centering
    \includegraphics[width=\textwidth]{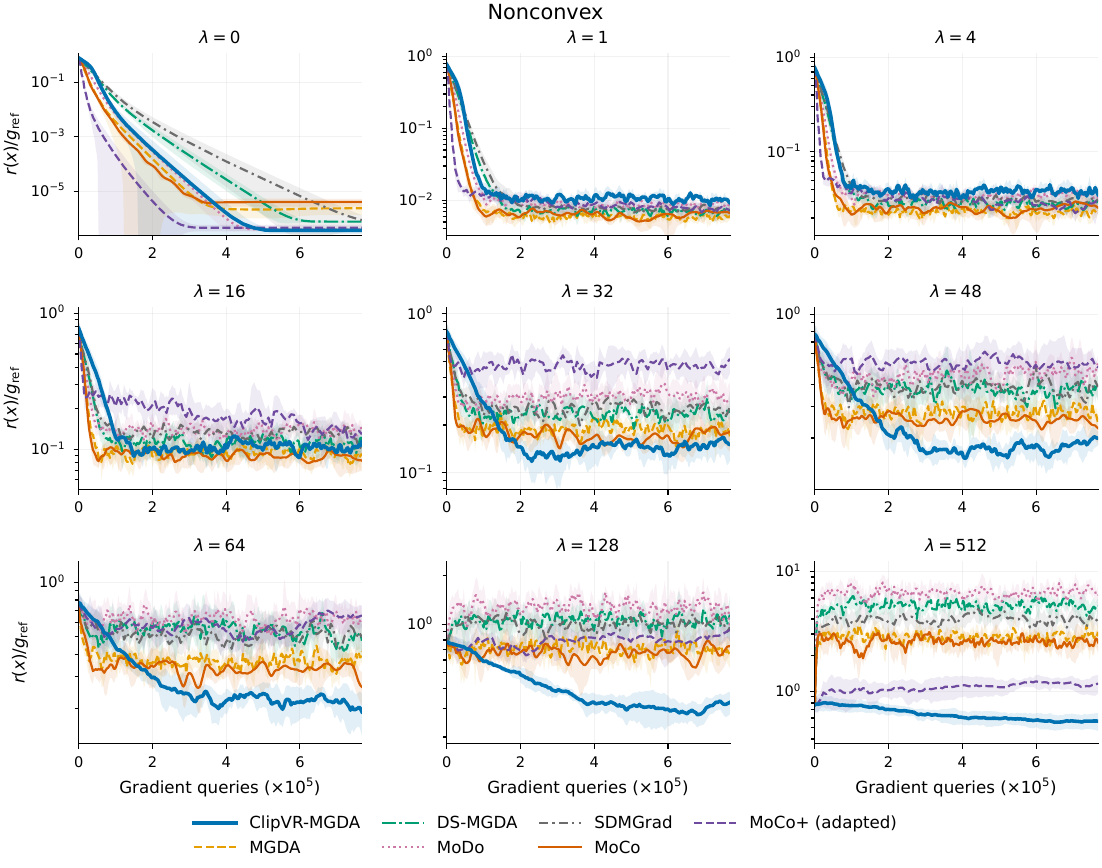}
    \caption{Nonconvex generalized-smooth population: normalized Pareto residual at all nine relative noise levels, using the same aggregation as Figure~\ref{fig:synthetic_all_quad}.}
    \label{fig:synthetic_all_psi}
\end{figure}

\begin{figure}[p]
    \centering
    \includegraphics[width=\textwidth]{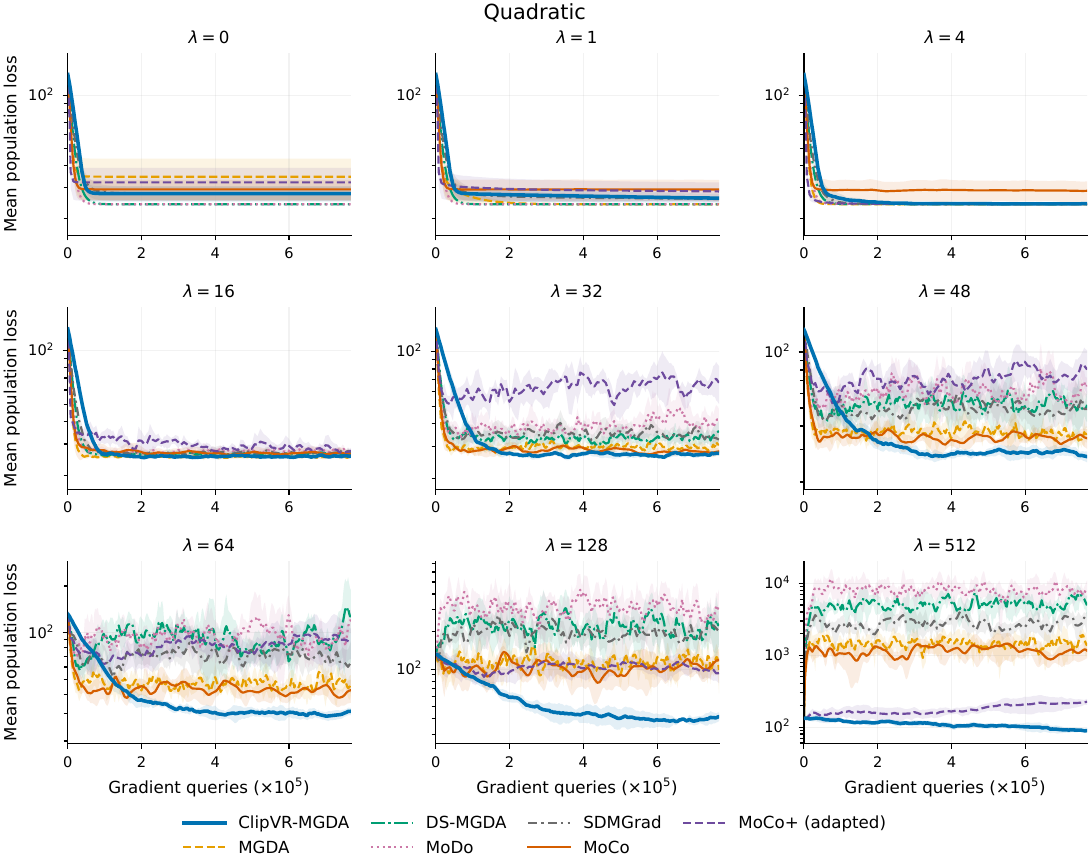}
    \caption{Quadratic population: mean population loss $K^{-1}\sum_k f^k(x)$ at all nine relative noise levels. Mean and one sample standard deviation over five seeds; the loss is evaluated on the unperturbed population objectives.}
    \label{fig:synthetic_loss_quad}
\end{figure}

\begin{figure}[p]
    \centering
    \includegraphics[width=\textwidth]{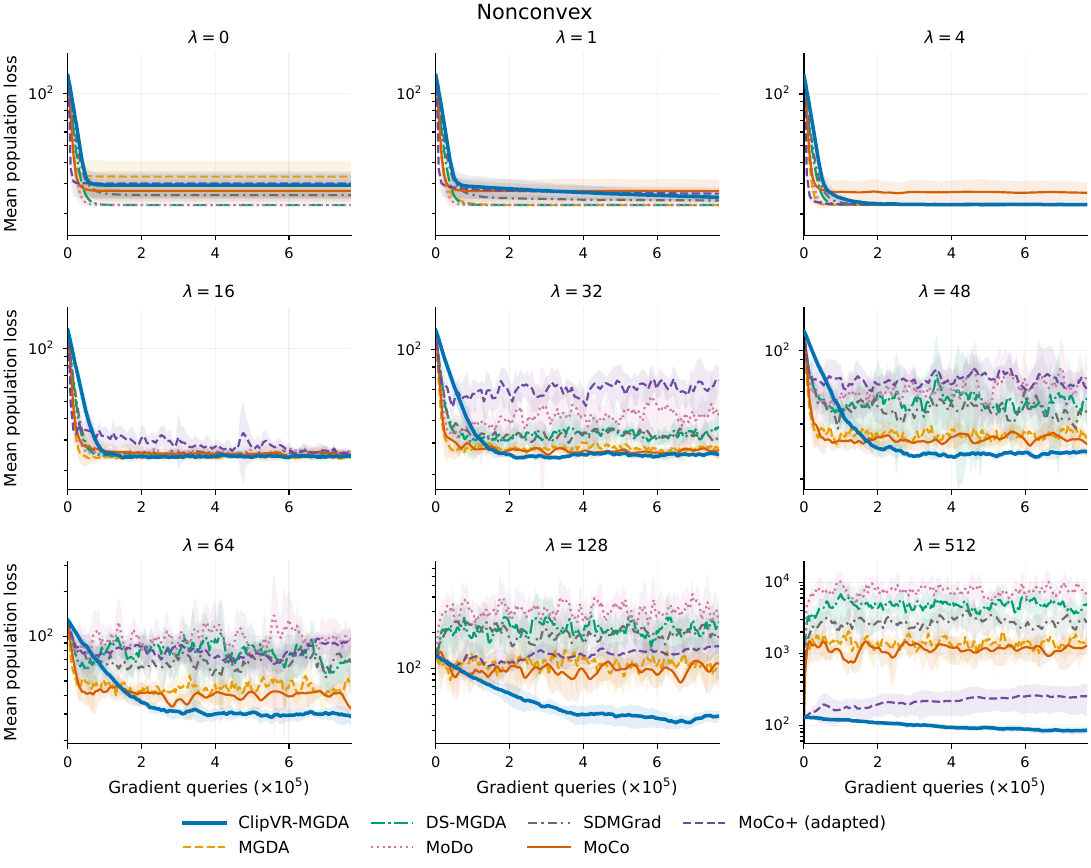}
    \caption{Nonconvex generalized-smooth population: mean population loss at all nine relative noise levels, using the same aggregation as Figure~\ref{fig:synthetic_loss_quad}.}
    \label{fig:synthetic_loss_psi}
\end{figure}

\paragraph{Results across noise levels.}
Figures~\ref{fig:synthetic_all_quad}--\ref{fig:synthetic_loss_psi} report all noise levels, including the deterministic setting. Table~\ref{tab:synthetic_auc_all} summarizes the query-AUC. At $\lambda=0,1,4,16$, ClipVR-MGDA does not consistently improve on the simpler stochastic baselines. Its lower mean AUC at $\lambda=48,64,128,512$ on both populations shows a more favorable response to strong noise under the fixed configurations. At $\lambda=64$, using the common nominal checkpoint cadence, ClipVR-MGDA confirms the $0.2$ threshold in $5/5$ quadratic and $4/5$ nonconvex runs; MoCo confirms it in $0/5$ quadratic and $1/5$ nonconvex runs, and the other baselines in $0/5$. At $\lambda=512$, all methods have $0/5$ confirmations, although ClipVR-MGDA has substantially lower mean loss and stationarity residual.

A lower AUC does not necessarily imply earlier threshold confirmation. These experiments demonstrate the noise robustness of the complete method under the stated protocol; they do not isolate the causal contribution of variance reduction from clipping or establish a universal empirical speedup.

\begin{table}[htbp]
\centering
\caption{Mean normalized Pareto residual over the query budget
(query-AUC; lower is better). Each cell shows the mean over five seeds
on the first line and $\pm$ one sample standard deviation on the second.
Bold marks the lowest unrounded mean within each problem and noise level.}
\label{tab:synthetic_auc_all}

\setlength{\tabcolsep}{3pt}
\newcommand{\aucval}[2]{\shortstack[r]{$#1$\\$\pm #2$}}
\newcommand{\aucbest}[2]{\shortstack[r]{$\mathbf{#1}$\\$\mathbf{\pm #2}$}}

\begin{tabular}{@{}crrrrrrr@{}}
\toprule
$\lambda$ & \shortstack{ClipVR-\\MGDA} & MGDA & DS-MGDA
          & MoDo & SDMGrad & MoCo & MoCo+ \\
\midrule
\multicolumn{8}{@{}l}{\textit{Quadratic}} \\
0   & \aucval{0.031}{0.002}  & \aucval{0.014}{0.000}  & \aucval{0.028}{0.001} & \aucval{0.019}{0.001} & \aucval{0.030}{0.001} & \aucval{0.014}{0.000}  & \aucbest{0.006}{0.000} \\
1   & \aucval{0.040}{0.001}  & \aucval{0.019}{0.000}  & \aucval{0.033}{0.001} & \aucval{0.027}{0.001} & \aucval{0.036}{0.001} & \aucval{0.019}{0.001}  & \aucbest{0.014}{0.001} \\
4   & \aucval{0.066}{0.002}  & \aucbest{0.036}{0.001} & \aucval{0.051}{0.001} & \aucval{0.050}{0.001} & \aucval{0.056}{0.003} & \aucval{0.037}{0.003}  & \aucval{0.037}{0.001} \\
16  & \aucval{0.131}{0.005}  & \aucval{0.103}{0.003}  & \aucval{0.131}{0.001} & \aucval{0.148}{0.004} & \aucval{0.145}{0.004} & \aucbest{0.100}{0.006} & \aucval{0.187}{0.006} \\
32  & \aucval{0.189}{0.009}  & \aucval{0.193}{0.006}  & \aucval{0.240}{0.007} & \aucval{0.285}{0.008} & \aucval{0.263}{0.006} & \aucbest{0.176}{0.006} & \aucval{0.481}{0.015} \\
48  & \aucbest{0.237}{0.009} & \aucval{0.283}{0.007}  & \aucval{0.383}{0.015} & \aucval{0.445}{0.026} & \aucval{0.387}{0.014} & \aucval{0.260}{0.010}  & \aucval{0.529}{0.026} \\
64  & \aucbest{0.276}{0.013} & \aucval{0.368}{0.007}  & \aucval{0.584}{0.019} & \aucval{0.628}{0.017} & \aucval{0.522}{0.010} & \aucval{0.340}{0.013}  & \aucval{0.585}{0.036} \\
128 & \aucbest{0.416}{0.034} & \aucval{0.720}{0.012}  & \aucval{1.075}{0.041} & \aucval{1.277}{0.062} & \aucval{1.006}{0.012} & \aucval{0.674}{0.035}  & \aucval{0.690}{0.055} \\
512 & \aucbest{0.716}{0.058} & \aucval{2.868}{0.067}  & \aucval{5.355}{0.129} & \aucval{6.798}{0.355} & \aucval{4.008}{0.214} & \aucval{2.545}{0.120}  & \aucval{0.988}{0.118} \\
\midrule
\multicolumn{8}{@{}l}{\textit{Nonconvex}} \\
0   & \aucval{0.032}{0.004}  & \aucval{0.015}{0.002}  & \aucval{0.029}{0.003} & \aucval{0.021}{0.002} & \aucval{0.032}{0.003} & \aucval{0.016}{0.002}  & \aucbest{0.006}{0.001} \\
1   & \aucval{0.041}{0.003}  & \aucval{0.021}{0.002}  & \aucval{0.035}{0.003} & \aucval{0.028}{0.003} & \aucval{0.038}{0.003} & \aucval{0.021}{0.002}  & \aucbest{0.015}{0.001} \\
4   & \aucval{0.068}{0.004}  & \aucbest{0.037}{0.002} & \aucval{0.054}{0.003} & \aucval{0.052}{0.003} & \aucval{0.058}{0.004} & \aucval{0.039}{0.003}  & \aucval{0.038}{0.001} \\
16  & \aucval{0.139}{0.008}  & \aucval{0.106}{0.002}  & \aucval{0.131}{0.005} & \aucval{0.151}{0.007} & \aucval{0.150}{0.002} & \aucbest{0.102}{0.006} & \aucval{0.187}{0.021} \\
32  & \aucval{0.193}{0.015}  & \aucval{0.197}{0.004}  & \aucval{0.248}{0.013} & \aucval{0.306}{0.027} & \aucval{0.269}{0.007} & \aucbest{0.182}{0.005} & \aucval{0.475}{0.045} \\
48  & \aucbest{0.241}{0.015} & \aucval{0.285}{0.006}  & \aucval{0.387}{0.028} & \aucval{0.456}{0.025} & \aucval{0.396}{0.014} & \aucval{0.264}{0.009}  & \aucval{0.535}{0.062} \\
64  & \aucbest{0.295}{0.024} & \aucval{0.373}{0.010}  & \aucval{0.543}{0.039} & \aucval{0.633}{0.030} & \aucval{0.518}{0.019} & \aucval{0.340}{0.010}  & \aucval{0.579}{0.050} \\
128 & \aucbest{0.411}{0.018} & \aucval{0.717}{0.012}  & \aucval{1.053}{0.028} & \aucval{1.274}{0.035} & \aucval{1.012}{0.036} & \aucval{0.663}{0.026}  & \aucval{0.788}{0.038} \\
512 & \aucbest{0.645}{0.050} & \aucval{2.846}{0.091}  & \aucval{5.176}{0.175} & \aucval{6.566}{0.172} & \aucval{3.957}{0.091} & \aucval{2.597}{0.111}  & \aucval{1.078}{0.149} \\
\bottomrule
\end{tabular}
\end{table}

\clearpage

\end{document}